\documentclass{article}

\usepackage{PRIMEarxiv}

\usepackage[utf8]{inputenc}
\usepackage[T1]{fontenc}
\usepackage{hyperref}
\hypersetup{
    colorlinks=true,
    linkcolor=black,
    citecolor=black,
    urlcolor=blue,
    filecolor=black,
    pdftitle = {Agentic Aerospace Engineering Design Case Study Using GenAI Workbench},
    pdfkeywords = {LLM Agents; Agentic Engineering Design; GenAI Workbench; Aerospace Design; RocketPy; Budget-Controlled Evaluation; Simulator-Verified Tasks},
    pdfauthor = {H. Sinan Bank and Daniel R. Herber},
}
\usepackage{url}
\usepackage{booktabs}
\usepackage{amsfonts}
\usepackage{amsmath}
\usepackage{nicefrac}
\usepackage{microtype}
\usepackage{fancyhdr}
\usepackage{graphicx}
\graphicspath{{media/}}
\usepackage[version=4]{mhchem}
\usepackage{siunitx}
\usepackage{longtable,tabularx}
\usepackage{xcolor}
\usepackage{tikz}
\usetikzlibrary{arrows.meta,positioning,calc}

\definecolor{gsblue}{HTML}{4285F4}
\DeclareRobustCommand{\gsicon}{%
	\begin{tikzpicture}[baseline=-0.35em]
	\draw[gsblue, fill=gsblue] (0,0) circle [radius=0.16];
	\node[white] at (0,0) {\fontfamily{phv}\selectfont\bfseries\tiny G};
	\end{tikzpicture}%
}

\newcommand{\scholarauthorA}{vU6oBhwAAAAJ}
\newcommand{\scholarauthorB}{rn7gJxMAAAAJ}
\newcommand{\scholarA}{\hspace{0.25em}\href{https://scholar.google.com/citations?user=\scholarauthorA}{\gsicon}}
\newcommand{\scholarB}{\hspace{0.25em}\href{https://scholar.google.com/citations?user=\scholarauthorB}{\gsicon}}

\title{Agentic Aerospace Engineering Design Case Study Using GenAI Workbench
\thanks{\textit{\underline{Citation}}:
\textbf{H.S. Bank and D.R. Herber. Agentic Aerospace Engineering Design Case Study Using GenAI Workbench. In AIAA SciTech 2027 Forum, American Institute of Aeronautics and Astronautics, 2027.}}
}

\author{
  H. Sinan Bank\scholarA\thanks{Corresponding author} \\
  Department of Systems Engineering \\
  Colorado State University \\
  Fort Collins, Colorado, USA \\
  \texttt{sinan.bank@colostate.edu} \\
  \And
  Daniel R. Herber\scholarB \\
  Department of Systems Engineering \\
  Colorado State University \\
  Fort Collins, Colorado, USA \\
  \texttt{daniel.herber@colostate.edu} \\
}

\begin{document}
\maketitle

\begin{abstract}
Large language model (LLM) agents that revise engineering designs are evaluated against simulators, yet scores rarely state the task demand measured or the budget spent. This paper presents the GenAI Workbench (GAIW), in which planner, generator, critic, and runner roles carry out three separately scored tasks on rocket designs, namely unaided apogee prediction, design generation, and repair of a seeded stability failure, with all simulation delegated to the RocketPy flight simulator. Six open-weight model configurations were evaluated on 66 tasks under independently varied LLM-token and simulator-call budgets, for 5{,}940 runs in total. First, when asked for the number before any working, five configurations show no clear pass-rate advantage over a constant guess in apogee prediction under a 10\% tolerance. One reasoning model passes 34 of 66 runs at about 35{,}000 tokens per prediction. Second, the 72-billion-parameter model ends 51 of 66 generation runs with a passing design, but the generation task definition left the drag coefficients to the model, a gap that was found by auditing every accepted design. On re-simulation with the task's drag, 16 of those 51 designs still pass, against 6 of its 66 first proposals. Repair, which drag does not affect, passes in 65 of 66 runs. Third, rankings depend on the token budget under fixed thinking allowances. Fourth, the smallest model and a 4-bit export submit rockets assembled in reverse in most generation simulator calls. Measured tokens, simulator calls, and GPU energy are reported.
\end{abstract}


\section*{Nomenclature}

{\renewcommand\arraystretch{1.0}
\noindent\begin{longtable}{@{}l @{\quad=\quad} l@{}}
$N_t$ & number of LLM prompt and completion tokens consumed per run \\
$E_g$ & GPU energy consumed by LLM calls per run, J \\
$N_s$ & number of simulator calls per run \\
$T_s$ & simulator wall-clock time per run, s \\
$\mathcal{R}$ & band annotation of a task, $\mathcal{R} = \langle \text{mach}, \text{motor}, \text{geometry} \rangle$ \\
$\mathcal{C}$ & capability, $\mathcal{C} \in \{\text{reasoning}, \text{generation}, \text{repair}\}$ \\
L, S & LLM-token budget and simulator-call budget of a budget cell
\end{longtable}}
\addtocounter{table}{-1}

\section{Introduction}
Large language model (LLM) agents that propose, evaluate, or revise engineering designs have consolidated around a methodological pattern in which the agent proposes a design, an executable simulator tests it, and a metric quantifies the outcome. Recent benchmarks share this scaffold, spanning domains from rocketry~\cite{simonds2025llms} and finite-element analysis~\cite{mudur2025feabench} to broad multi-domain engineering-design suites~\cite{guo2025toward,felten2025engibench}. Two reporting choices are common in this work. First, a single score is given for an agentic loop in which predicting a quantity, producing a design, and revising it after feedback all contribute. Second, cost is reported as a single LLM-side scalar, in tokens or dollars, when it is reported at all.

These choices leave two questions open. The first is which task demand a score reflects. FEABench~\cite{mudur2025feabench} compares one-shot and multi-turn strategies and reports an 88\% executable-call rate on its best strategy alongside a far lower target-match rate, which shows that producing something that runs and converging on a target are different demands. RocketBench~\cite{simonds2025llms} reports that frontier models plateau below human experts and attributes the gap qualitatively to weak iteration from feedback. Neither gives each demand its own task definition, pass rule, and budget. The second question is what a score costs. SimulCost~\cite{cao2026simulcost} argues that benchmarks which record wall-clock time mix LLM inference cost with solver execution cost, and ScienceAgentBench~\cite{chen2025scienceagentbench} elevates API cost in dollars to a first-class metric. A score obtained with an unstated number of tokens and simulator calls cannot be compared with another.

This paper presents the GenAI Workbench (GAIW), a workbench in which a multi-agent role decomposition (planner, generator, critic, runner) carries out reasoning, generation, and repair over engineering designs as three individually invocable capability modes, each with its own task definition and pass rule. All simulation is performed by external tools reached through a tool-interfacing layer under a uniform call interface, and in this study the tool is the RocketPy flight simulator~\cite{ceotto2021rocketpy}. The paper then reports a capability-specific, budget-controlled evaluation of openly available LLMs on simulator-verified rocket tasks. Three research questions organize the study.

\begin{itemize}
\item \textbf{RQ1. Capability Definitions (Design Objective).} Define the tasks under which a workbench can evaluate reasoning, generation, and repair over engineering designs separately, each checked by executable simulation.
\item \textbf{RQ2. Performance under Budgets.} How do openly available LLM backbones of increasing scale perform on each task inside GAIW, relative to a null-action floor, as the LLM-token budget and the simulator-call budget are varied independently?
\item \textbf{RQ3. Failure Analysis.} On the same tasks, how much success comes from the first proposal and how much from iterating on simulator feedback, and how do failing runs end?
\end{itemize}

The contributions are the following.
\begin{enumerate}
\item GAIW's two-layer architecture, the instrument of the evaluation, with an agent layer of four roles and a tool-interfacing layer through which all simulation is delegated to external tools.
\item A task suite of 66 schema-validated, procedurally generated rocket tasks, 22 for each of three capabilities, annotated by Mach band and motor class and verified by RocketPy.
\item A completed evaluation of six model configurations (5{,}940 runs) under five budget cells that vary token and simulator-call budgets independently, with measured tokens, simulator calls, simulator time, and GPU energy, and with uncertainty computed over tasks.
\item Four empirical findings. In apogee prediction, five of six configurations show no clear pass-rate advantage over a constant guess. Generation designs pass more often at the end of the simulator-guided workflow than on a first proposal, which under the task's drag holds for Qwen2.5-72B and Qwen3.5-397B-A17B only, and an audit shows that most passing generation designs relied on drag coefficients that the task definition left free. Model rankings reverse with the token budget when thinking allowances are fixed per call. A reversed-geometry failure, counted by an automatic check over every simulator call, dominates the failures of the smallest model on both serving hosts and of a 4-bit export on one.
\end{enumerate}

The remainder of this paper is organized as follows. Section~\ref{sec:related} surveys related work. Section~\ref{sec:methodology} describes the GAIW architecture, the capability definitions, the task suite, the harness, and the failure analysis. Section~\ref{sec:experimental} describes the experimental setup. Section~\ref{sec:results} reports the results, Section~\ref{sec:discussion} discusses them and states the limitations, and Section~\ref{sec:conclusion} concludes.

\section{Related Work}\label{sec:related}

\subsection{Executable-Simulator Benchmarks for LLM-Based Engineering-Design Agents}

RocketBench~\cite{simonds2025llms} is, to the authors' knowledge, the only reported aerospace LLM-agent design benchmark with an executable simulator in the loop. It covers two tasks, target altitude and precision landing, and reports a plateau between frontier models and human experts. EngDesign~\cite{guo2025toward} offers 101 tasks across nine engineering domains. Aerospace is not among the domains, although a few tasks have aerospace subject matter. FEABench~\cite{mudur2025feabench} compares one-shot with multi-turn agent strategies and reports an 88\% executable-call rate on its best strategy, while only 1 of 15 problems returned a target value within 10\% of the reference, a match its authors attribute to a software default. It also provides a structural failure decomposition by geometry, material, physics, mesh, and solver. The EngiBench framework of Felten et al.~\cite{felten2025engibench} consolidates a unified, structured task interface across multiple physics-design domains (airfoil aerodynamics, heat conduction, photonics, power electronics, and structural elasticity). A different benchmark of the same name, by Zhou et al.~\cite{zhou2026engibench}, poses engineering problems at graded difficulty levels and is used in Section~\ref{sec:experimental} only to motivate the choice of model family. The present work evaluates three tasks (prediction, generation, repair) on one family of rocket designs, each with its own pass rule, under token and simulator-call budgets that are varied independently.

\subsection{Multi-Agent Architectures with Simulator Feedback}

The dominant architectural pattern in 2024--2026 work on LLM agents for engineering design is multi-agent role decomposition with feedback in the loop. MetaOpenFOAM~\cite{chen2024metaopenfoam} uses Architect, InputWriter, Runner, and Reviewer roles with OpenFOAM-based feedback, reporting an 85\% pass-rate at \$0.22 per test on its eight-task suite. TurboAgent~\cite{du2026turboagent} chains a planning agent with specialized blade-generation, prediction, optimization, and physics-validation agents, using CFD validation for turbomachinery. Ocker et al.~\cite{ocker2025idea} use role-decomposed Vision Language Model (VLM) agents (requirements engineering, CAD engineering, vision-based quality assurance) for parametric CAD generation. Guo et al.~\cite{guo2025multidisciplinary} present an MDO Agent for multidisciplinary design optimization. Jadhav and Barati Farimani~\cite{jadhav2026large} demonstrate an LLM agent acting as a mechanical designer that generates, evaluates, and refines structural designs via FEM-grounded feedback. In the aerospace cluster, Samplawski et al.~\cite{samplawski2025agent} present \emph{AGENT}, an aerial-vehicle generation tool over the AircraftVerse dataset~\cite{cobb2023aircraftverse} (27{,}714 designs). Da Cruz Silva et al.~\cite{da2025retrieval} introduce the AeroEngQA aircraft-engineering QA benchmark for evaluating zero-shot, in-context, and retrieval-augmented prompting, the closest AIAA-archival LLM-aerospace precedent, which measures QA accuracy and involves no simulator feedback. Across this body of work, role decomposition is coupled to a single fused agentic loop, and neither role responsibilities nor evaluation are separated by capability.

\subsection{Cost-Aware Evaluation}

ScienceAgentBench~\cite{chen2025scienceagentbench} elevates API cost in USD as one of four official metrics. Kapoor et al.~\cite{kapoor2024ai} argue for cost as a first-class evaluation axis. CORE-Bench~\cite{siegel2024core} evaluates LLM agents on computational-reproducibility tasks under an explicit cost cap of \$4 per task across all difficulty splits, with a supplementary \$10-cap run on the hard split. SimulCost~\cite{cao2026simulcost} is the first benchmark to evaluate LLMs' cost-awareness in tuning physics simulations, and it reports LLM inference cost and solver execution cost as two quantities, whereas benchmarks that record wall-clock time alone merge them. Wang et al.~\cite{wang2024reasoning} examine reasoning under token budgets. What remains absent is a protocol that meters the LLM and simulator axes simultaneously and ablates each under \emph{independent} budgets.

\subsection{Failure Analysis of Agent Runs}

Empirical, post-hoc, inter-rater-validated failure-mode taxonomies are mature in software-engineering agent evaluation. MAST~\cite{cemri2025multi} builds a multi-agent failure-mode taxonomy via Grounded-Theory analysis of more than 150 manually annotated traces, with inter-annotator $\kappa = 0.88$ on a subset labeled by three annotators, and then scales to a broader 1{,}642-trace dataset annotated by a calibrated LLM-as-judge pipeline. Liu et al.~\cite{liu2025empirical} derive a taxonomy of 3 phases, 9 categories, and 25 subcategories from 150 SWE-Bench-Verified failures. TRAIL~\cite{deshpande2025trail} introduces a formal taxonomy of error types in agentic systems alongside a dataset of 148 human-annotated traces drawn from GAIA (general-assistant and information-retrieval tasks) and SWE-Bench (software engineering). To the authors' knowledge, no taxonomy of this kind has been reported for an engineering-simulator-verified setting. The present paper takes a first step in that setting with two failure analyses that are computed automatically from the saved trace of every run. The first records the state in which each run ends, and the second flags every simulator call whose rocket is assembled in reverse. A taxonomy built from traces labeled by hand, with measured agreement between labelers, is future work.

\subsection{Rocket Flight Simulation}

RocketPy~\cite{ceotto2021rocketpy}, the verifier used in this study, is an open-source six-degree-of-freedom flight simulator validated against real flight data from three university-team rockets, with apogee deviations on the order of 1\%. OpenRocket~\cite{niskanen2009development} is a widely used open-source design and simulation tool whose original validation reports approximately 10--15\% subsonic altitude accuracy. The fidelity of such low-order tools degrades outside the subsonic regime. A CFD-based study of one rocket reports that OpenRocket overpredicts drag coefficients by 12--73\% over Mach 0.2--3.0~\cite{seiz2024finding}, and Ironbark~\cite{galletly2026ironbark} was developed for the transonic and supersonic regimes. Schrum and Crosby~\cite{schrum2025quality} apply Quality-Diversity evolution over fin, nose-cone, and body-tube parameters, and Pandey and Pandey~\cite{pandey2025amortized} train a neural network on synthetic flights to estimate aerodynamic parameters. Neither study employs LLM agents.

\section{Methodology}\label{sec:methodology}

\subsection{GAIW Architecture}\label{sec:architecture}

GAIW is structured as two cooperating layers, and the methodology that follows uses these layers as primitives. The workbench itself contains no native physics implementation. Physical simulation is delegated to external tools reached through the tool-interfacing layer, and the harness computes task metrics and applies the pass rules. This posture is intended to let the workbench adapt to the engineering tools its users need.

\subsubsection{Agent Layer}
The agent layer is a multi-agent role decomposition with four roles: the \emph{planner}, the \emph{generator}, the \emph{critic}, and the \emph{runner}. Each role has its own inputs, allowed tool calls, and output shape. The relative weight of each role varies across the reasoning, generation, and repair capability modes that the methodology defines next.

\subsubsection{Tool-Interfacing Layer}
The tool-interfacing layer is a uniform call interface to external simulation and analysis tools. In this study, the interface serves one tool, RocketPy, for six-degree-of-freedom flight-mechanics evaluation. An adapter for MATLAB is registered behind the same interface, and tasks that need it, such as control-system synthesis and structural dynamics, are future work. The interface marshals task-card inputs into tool-specific parameters, dispatches the call as an out-of-process subordinate, captures structured results, and surfaces them back to the caller. The agent layer accesses tools through this interface, and the harness uses the same interface for verification. Every external tool runs as a separate process.

\subsection{Methodology Roadmap}

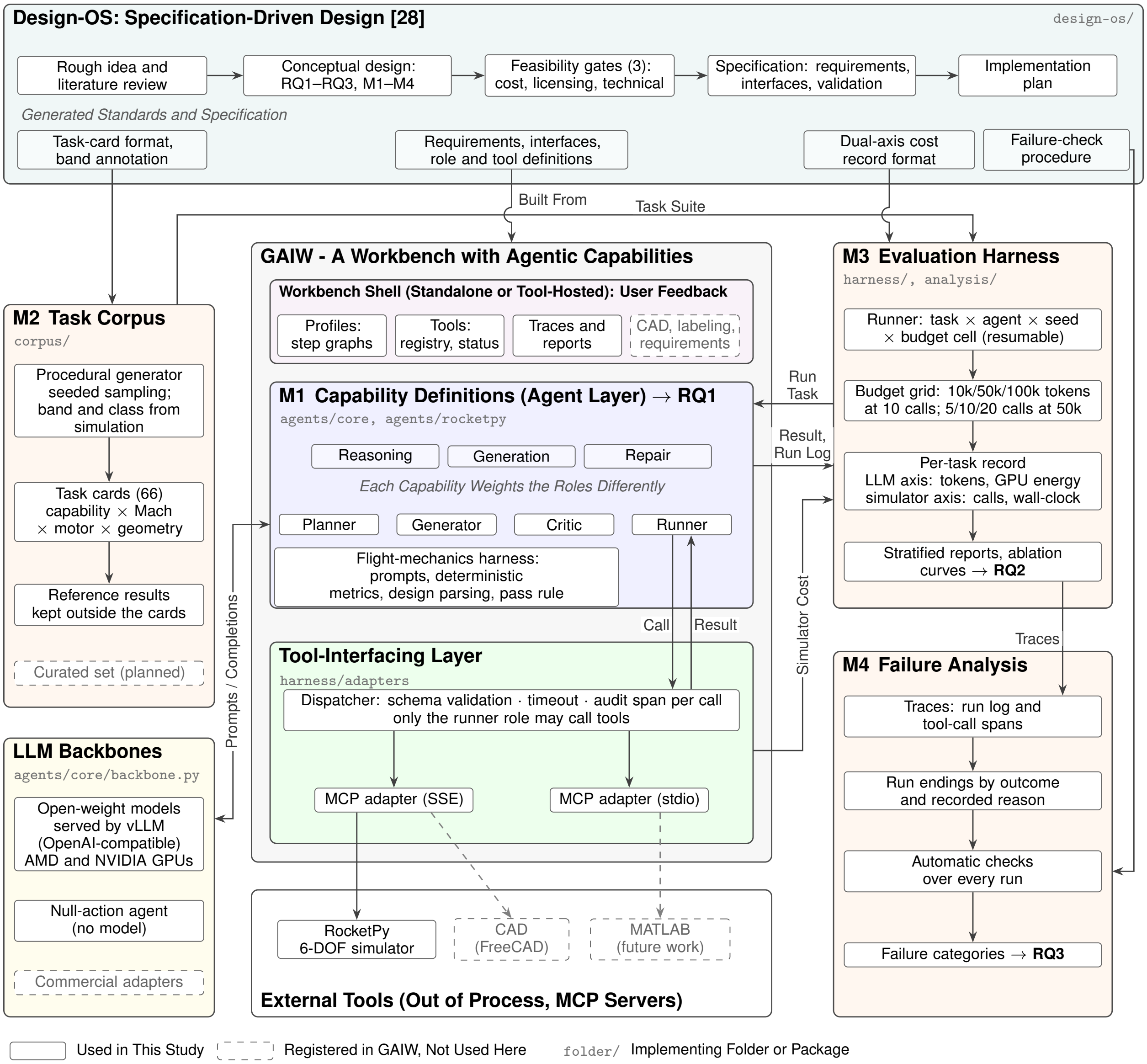
\begin{figure}[hbt!]
\centering
\resizebox{\linewidth}{!}{%
\begin{tikzpicture}[x=1cm,y=1cm,
  frame/.style={draw=black!70, rounded corners=3pt, line width=0.6pt},
  gaiwf/.style={frame, fill=black!3},
  meth/.style={frame, fill=orange!6},
  agent/.style={frame, fill=blue!6},
  tool/.style={frame, fill=green!7},
  user/.style={frame, fill=violet!5},
  ext/.style={frame, fill=white},
  bb/.style={frame, fill=yellow!8},
  chip/.style={draw=black!60, rounded corners=1.5pt, fill=white, align=center, font=\sffamily\scriptsize, inner sep=2.2pt},
  unused/.style={chip, dashed, text=black!60},
  ttl/.style={font=\sffamily\footnotesize\bfseries, anchor=north west, inner sep=1pt},
  mod/.style={font=\ttfamily\scriptsize, text=black!55, inner sep=1pt},
  arr/.style={-{Stealth[length=1.8mm]}, line width=0.6pt, draw=black!75},
  darr/.style={arr, dashed, draw=black!50},
  lbl/.style={font=\sffamily\scriptsize, text=black!80, inner sep=1pt, fill=white}
]
\draw[meth] (0,3.4) rectangle (3.4,9.9);
\node[ttl] at (0.1,9.85) {M2\, Task Corpus};
\node[mod, anchor=north west] at (0.12,9.45) {corpus/};
\node[chip, text width=2.9cm] (gen)   at (1.7,8.35) {Procedural generator\\seeded sampling;\\band and class from\\simulation};
\node[chip, text width=2.9cm] (cards) at (1.7,6.55) {Task cards (66)\\capability $\times$ Mach\\$\times$ motor $\times$ geometry};
\node[chip, text width=2.9cm] (ref)   at (1.7,5.05) {Reference results\\kept outside the cards};
\node[unused, text width=2.9cm]       at (1.7,3.95) {Curated set (planned)};
\draw[arr] (gen) -- (cards);
\draw[arr] (cards) -- (ref);

\draw[bb] (0,-1.6) rectangle (3.4,2.9);
\node[ttl] at (0.1,2.85) {LLM Backbones};
\node[mod, anchor=north west] at (0.12,2.45) {agents/core/backbone.py};
\node[chip, text width=2.9cm] at (1.7,1.35) {Open-weight models\\served by vLLM\\(OpenAI-compatible)\\AMD and NVIDIA GPUs};
\node[chip, text width=2.9cm] at (1.7,-0.05) {Null-action agent\\(no model)};
\node[unused, text width=2.9cm] at (1.7,-1.05) {Commercial adapters};

\draw[gaiwf] (4.0,0.9) rectangle (12.4,10.9);
\node[ttl] at (4.1,10.85) {GAIW - A Workbench with Agentic Capabilities};

\draw[user] (4.3,8.95) rectangle (12.1,10.3);
\node[ttl, font=\sffamily\scriptsize\bfseries] at (4.4,10.25) {Workbench Shell (Standalone or Tool-Hosted): User Feedback};
\node[chip, text width=1.6cm] at (5.3,9.4) {Profiles:\\step graphs};
\node[chip, text width=1.6cm] at (7.2,9.4) {Tools:\\registry, status};
\node[chip, text width=1.6cm] at (9.1,9.4) {Traces and\\reports};
\node[unused, text width=1.6cm] at (11.0,9.4) {CAD, labeling,\\requirements};

\draw[agent] (4.3,5.0) rectangle (12.1,8.65);
\node[ttl] at (4.4,8.6) {M1\, Capability Definitions (Agent Layer) $\rightarrow$ RQ1};
\node[mod, anchor=north west] at (4.42,8.2) {agents/core, agents/rocketpy};
\node[chip, text width=1.9cm, fill=blue!3] (cr) at (6.0,7.45) {Reasoning};
\node[chip, text width=1.9cm, fill=blue!3] (cg) at (8.2,7.45) {Generation};
\node[chip, text width=1.9cm, fill=blue!3] (cp) at (10.4,7.45) {Repair};
\node[font=\sffamily\scriptsize\itshape, text=black!65] at (8.2,6.95) {Each Capability Weights the Roles Differently};
\node[chip, text width=1.45cm] (planner) at (5.25,6.35) {Planner};
\node[chip, text width=1.45cm] (genr)    at (7.15,6.35) {Generator};
\node[chip, text width=1.45cm] (critic)  at (9.05,6.35) {Critic};
\node[chip, text width=1.45cm] (runner)  at (10.95,6.35) {Runner};
\node[chip, text width=5.4cm] (harn) at (7.15,5.5) {Flight-mechanics harness: prompts, deterministic\\metrics, design parsing, pass rule};

\draw[tool] (4.3,1.2) rectangle (12.1,4.45);
\node[ttl] at (4.4,4.4) {Tool-Interfacing Layer};
\node[mod, anchor=north west] at (4.42,3.97) {harness/adapters};
\node[chip, text width=7.2cm] (disp) at (8.2,3.35) {Dispatcher: schema validation $\cdot$ timeout $\cdot$ audit span per call\\only the runner role may call tools};
\node[chip, text width=2.4cm] (sse)   at (6.3,1.9) {MCP adapter (SSE)};
\node[chip, text width=2.4cm] (stdio) at (10.1,1.9) {MCP adapter (stdio)};
\draw[arr] (disp.south -| sse) -- (sse);
\draw[arr] (disp.south -| stdio) -- (stdio);
\draw[arr] ($(runner.south)+(-0.15,0)$) -- node[lbl, left, pos=0.58] {Call} ($(runner.south |- disp.north)+(-0.15,0)$);
\draw[arr] ($(runner.south |- disp.north)+(0.15,0)$) -- node[lbl, right, pos=0.42] {Result} ($(runner.south)+(0.15,0)$);

\draw[ext] (4.0,-1.6) rectangle (12.4,0.45);
\node[ttl, anchor=south west] at (4.1,-1.55) {External Tools (Out of Process, MCP Servers)};
\node[chip, text width=2.4cm] (rp)  at (5.7,-0.35) {RocketPy\\6-DOF simulator};
\node[unused, text width=2.1cm] (ml) at (10.6,-0.35) {MATLAB\\(future work)};
\node[unused, text width=1.7cm] (cad) at (8.2,-0.35) {CAD\\(FreeCAD)};
\draw[arr] (sse.south -| rp) -- (rp.north);
\draw[darr] ($(sse.south)!-1!(sse.south -| rp)$) -- (cad.north);
\draw[darr] (stdio.south -| ml) -- (ml.north);

\draw[meth] (13.4,5.0) rectangle (17.9,10.9);
\node[ttl] at (13.5,10.85) {M3\, Evaluation Harness};
\node[mod, anchor=north west] at (13.52,10.45) {harness/, analysis/};
\node[chip, text width=4.0cm] (run)  at (15.65,9.5)  {Runner: task $\times$ agent $\times$ seed\\$\times$ budget cell (resumable)};
\node[chip, text width=4.0cm] (grid) at (15.65,8.35) {Budget grid: 10k/50k/100k tokens\\at 10 calls; 5/10/20 calls at 50k};
\node[chip, text width=4.0cm] (rec)  at (15.65,7.05) {Per-task record\\LLM axis: tokens, GPU energy\\simulator axis: calls, wall-clock};
\node[chip, text width=4.0cm] (rep)  at (15.65,5.75) {Stratified reports, ablation\\curves $\rightarrow$ \textbf{RQ2}};
\draw[arr] (run) -- (grid); \draw[arr] (grid) -- (rec); \draw[arr] (rec) -- (rep);

\draw[meth] (13.4,-1.6) rectangle (17.9,4.3);
\node[ttl] at (13.5,4.25) {M4\, Failure Analysis};
\node[chip, text width=4.0cm] (tr)  at (15.65,3.25) {Traces: run log and\\tool-call spans};
\node[chip, text width=4.0cm] (smp) at (15.65,2.05) {Run endings by outcome\\and recorded reason};
\node[chip, text width=4.0cm] (cod) at (15.65,0.75) {Automatic checks\\over every run};
\node[chip, text width=4.0cm] (tax) at (15.65,-0.6) {Failure categories $\rightarrow$ \textbf{RQ3}};
\draw[arr] (tr) -- (smp); \draw[arr] (smp) -- (cod); \draw[arr] (cod) -- (tax);

\draw[arr] (2.8,9.9) -- (2.8,11.35) -- node[lbl, above, pos=0.62] {Task Suite} (15.65,11.35) -- (15.65,10.9);
\draw[arr] (13.4,8.3) -- (12.1,8.3);
\node[lbl, anchor=south, align=center] at (12.9,8.33) {Run\\Task};
\draw[arr] (12.1,7.3) -- (13.4,7.3);
\node[lbl, anchor=south, align=center] at (12.9,7.33) {Result,\\Run Log};
\draw[arr, {Stealth[length=1.8mm]}-{Stealth[length=1.8mm]}] (4.3,6.35) -- (3.7,6.35) -- node[lbl, rotate=90, pos=0.5] {Prompts / Completions} (3.7,1.6) -- (3.4,1.6);
\draw[arr] (12.1,2.7) -- (12.9,2.7) -- node[lbl, rotate=90, pos=0.5] {Simulator Cost} (12.9,6.75) -- (13.4,6.75);
\draw[arr] ($(rep.south)+(1.45,0)$) -- node[lbl, left] {Traces} ($(tr.north)+(1.45,0)$);

\draw[frame, fill=teal!6] (0,11.85) rectangle (18.4,14.75);
\node[ttl] at (0.1,14.7) {Design-OS: Specification-Driven Design~\cite{bank2026designos}};
\node[mod, anchor=north east] at (18.3,14.66) {design-os/};
\node[chip, text width=2.9cm] (d1) at (1.75,13.6)  {Rough idea and\\literature review};
\node[chip, text width=3.2cm] (d2) at (5.55,13.6)  {Conceptual design:\\RQ1--RQ3, M1--M4};
\node[chip, text width=2.9cm] (d3) at (9.3,13.6)   {Feasibility gates (3):\\cost, licensing, technical};
\node[chip, text width=3.2cm] (d4) at (13.05,13.6) {Specification: requirements,\\interfaces, validation};
\node[chip, text width=2.4cm] (d5) at (16.7,13.6)  {Implementation\\plan};
\draw[arr] (d1) -- (d2); \draw[arr] (d2) -- (d3); \draw[arr] (d3) -- (d4); \draw[arr] (d4) -- (d5);
\node[font=\sffamily\scriptsize\itshape, text=black!65, anchor=west] at (0.15,12.95) {Generated Standards and Specification};
\node[chip, text width=2.9cm, fill=teal!3] (s1) at (1.75,12.4) {Task-card format,\\band annotation};
\node[chip, text width=3.6cm, fill=teal!3] (s2) at (8.2,12.4)  {Requirements, interfaces,\\role and tool definitions};
\node[chip, text width=2.6cm, fill=teal!3] (s3) at (14.3,12.4) {Dual-axis cost\\record format};
\node[chip, text width=2.2cm, fill=teal!3] (s4) at (17.0,12.4) {Failure-check\\procedure};
\draw[arr] (s1.south) -- (1.75,9.9);
\draw[arr] (s2.south) -- (8.2,11.47) arc[start angle=90, end angle=270, radius=0.12] -- (8.2,10.9);
\node[lbl, anchor=west] at (8.27,11.6) {Built From};
\draw[arr] (s3.south) -- (14.3,11.47) arc[start angle=90, end angle=270, radius=0.12] -- (14.3,10.9);
\draw[arr] (s4.east) -- (18.25,12.4) -- (18.25,0.75) -- (17.9,0.75);

\node[chip, minimum width=0.9cm] (lg1) at (0.55,-2.15) {\phantom{x}};
\node[font=\sffamily\scriptsize, anchor=west] at (1.05,-2.15) {Used in This Study};
\node[unused, minimum width=0.9cm] (lg2) at (3.9,-2.15) {\phantom{x}};
\node[font=\sffamily\scriptsize, anchor=west] at (4.4,-2.15) {Registered in GAIW, Not Used Here};
\node[mod, anchor=west] at (9.0,-2.15) {folder/};
\node[font=\sffamily\scriptsize, anchor=west] at (10.0,-2.15) {Implementing Folder or Package};
\end{tikzpicture}}
\caption{\label{fig:methodology} Study specification (Design-OS~\cite{bank2026designos}), methodology M1--M4, and GAIW software architecture.}
\end{figure}

The study is organized as four methods (M1--M4). M2 is enabling and supports all three research questions, and M1, M3, and M4 each anchor one research question. Table~\ref{tab:rq-method} summarizes the mapping. The research questions, the methods, and the standards that fix the task-card format, the band annotation, the cost record, and the failure-check procedure were specified with Design-OS~\cite{bank2026designos}, a specification-driven design process. Figure~\ref{fig:methodology} places M1--M4 around the two layers of GAIW and names the software components that implement each part. Dashed boxes in the figure mark components that are registered in GAIW and unused in this study, namely the CAD and MATLAB tool adapters, the curated task set, the commercial model adapters, and workbench pages for CAD, labeling, and requirements. External tools are reached through adapters that speak the Model Context Protocol (MCP)~\cite{anthropic2024mcp}.

\begin{table}[hbt!]
\caption{\label{tab:rq-method} Method-to-research-question map.}
\centering
\begin{tabular}{lccc}
\hline
Method & RQ1 & RQ2 & RQ3 \\
\hline
M1: Capability Definitions & \textbf{primary} & -- & -- \\
M2: Corpus and Capability-Stratified Task Suite & enabling & enabling & enabling \\
M3: Budget-Controlled Evaluation Harness with Dual-Axis Cost & -- & \textbf{primary} & -- \\
M4: Failure Analysis from Run Traces & -- & -- & \textbf{primary} \\
\hline
\end{tabular}
\end{table}

\subsection{Capability Definitions (M1)}\label{sec:capabilities}

GAIW exposes three capability modes. Each mode has its own task definition, which states what the agent is given, what it must return, and how the result is judged, and each uses the roles of Section~\ref{sec:architecture} differently. The descriptions below state what the evaluated implementation does.

\subsubsection{Reasoning Capability}
Given a complete rocket design and flight conditions, the task is to predict the apogee above the launch site. The planner makes one model call without access to the simulator and returns the prediction with its rationale. The runner then simulates the design once, and a deterministic check compares the prediction with the simulated apogee. A run passes when the prediction is within 10\% of the simulated value. The generator is unused, and no model call checks the planner's reasoning steps. The capability keeps the name \emph{reasoning} from the task-card schema, and what it measures is one unaided numerical prediction of apogee. The reply format asks for the number first and a rationale of three to six sentences after it (Appendix).

\subsubsection{Generation Capability}
Given a specification and a fixed motor, launch site, and rail, the task is to produce the rocket's airframe parameters (body radius, mass, nose, fins) so that the simulated flight meets the specification. A run passes when four conditions hold. The apogee is within the tolerance of the target, which is 5\% of the target rounded to 10~m and at least 50~m. The static margin is at least 1.5 calibers at both lift-off and burnout. The dry mass is at most 1.3 times that of the reference design. The rail-exit velocity is at least \SI{15}{\meter\per\second}. The target is the simulated apogee of the reference design, so every task has at least one solution. The airframe block that the generator returns also carries the power-on and power-off drag coefficients and the inertia. The generation task gives the generator no value for them, the harness passes whatever it returns to the simulator, and the pass rule leaves them unconstrained. The planner makes one call that frames targets, constraints, and design levers. The generator then proposes a design, the runner simulates it, and the critic receives the measurements and the deterministic verdict. When the design fails, the critic writes a short note on what to change. The generator's next proposal sees the designs, measurements, and notes of the last three attempts. The loop ends at the first passing design, when a budget is exhausted, when the generator repeats its previous design, or when the generator abstains by stating that the specification cannot be met.

\subsubsection{Repair Capability}
Given a design whose static margin has been pushed below the minimum by a seeded change to the fins, the task is to modify the airframe until the design is stable. The runner first simulates the seeded design, and its measurements are part of the task input. The loop is the same as in generation, and the generator returns a patch to the seeded design. A run passes when the static margin is at least 1.5 calibers, the dry mass is at most 1.3 times that of the reference design, and every condition that the seeded design satisfied still holds. Each repair card also declares that apogee should change by no more than 25\% from the seeded design, and the model sees this limit. The pass rule excludes the limit.

The three pass rates measure different task demands. Reasoning asks for a number without tool access, generation asks for a design that meets four conditions, and repair asks for one failing condition to be fixed while the others are kept. Reasoning runs take one model call, whereas generation and repair runs iterate on simulator feedback, so capability and iteration vary together in the task suite. To compare a single proposal with iteration on the same tasks, the analysis scores the first proposal of every generation and repair run separately from the run's final outcome (Section~\ref{sec:m4}).

Here, the role-decomposition pattern itself follows the dominant 2024--2026 architecture in CFD-AI and MDO-AI work~\cite{chen2024metaopenfoam,du2026turboagent,ocker2025idea,guo2025multidisciplinary}. GAIW departs from it in giving each capability its own task definition and budget and in delegating all physical simulation to external tools through the tool-interfacing layer.

\subsection{Corpus and Capability-Stratified Task Suite (M2)}

The task suite is organized as task cards in a schema-validated YAML format. Each card declares the following fields.
\begin{itemize}
\item capability, $\mathcal{C} \in \{\text{reasoning}, \text{generation}, \text{repair}\}$;
\item band annotation, $\mathcal{R} = \langle \text{mach}, \text{motor}, \text{geometry} \rangle$, with
  \begin{itemize}
  \item mach band $\in \{\text{subsonic}, \text{transonic}, \text{supersonic}\}$,
  \item motor class $\in \{\text{A--H}, \text{I--J}, \text{K--M}, \text{N+}\}$,
  \item geometry class $\in \{\text{standard-axisymmetric},$ $\text{multi-stage}, \text{parallel-stage}, \text{with-active-control}\}$;
  \end{itemize}
\item inputs and expected outputs;
\item verifier reference, naming the external simulator selected from the tool-interfacing layer;
\item metrics and the pass rule that combines them;
\item iteration mode, which is one call for reasoning cards and iteration from simulator feedback for generation and repair cards.
\end{itemize}
Capability and band annotation are enforced in continuous integration via a schema validator.

Tasks are annotated by Mach band, the band (subsonic, transonic, or supersonic) of the reference design's peak Mach number in RocketPy. Each task supplies RocketPy with a constant drag coefficient, so the Mach bands mark the peak flight speed of a task and not a distinct aerodynamic regime. The transonic drag rise is not modeled. This is a modeling choice of the task generator, which samples one power-on and one power-off drag coefficient between 0.4 and 0.6 for each task. RocketPy itself accepts a drag curve that varies with Mach number. Verification is framed as consistency with the task's verifier and makes no claim of absolute physical correctness.

The corpus evaluated here is produced by a procedural generator that samples component dimensions, motors, and launch conditions under a fixed seed and keeps a sampled design only when its simulated flight falls in the intended (Mach band $\times$ motor class) cell. The launch sites are synthetic. A latitude, a longitude, and an elevation are sampled independently, so a site need not be a real location, and the simulator uses the standard atmosphere at the sampled elevation. The corpus holds 66 task cards, 22 per capability, covering 11 of the 12 (Mach band $\times$ motor class) cells. Per capability, 8 tasks are subsonic, 8 transonic, and 6 supersonic. The three capabilities share the same 22 underlying designs. The geometry class is standard-axisymmetric throughout, because the simulator in the tool-interfacing layer models single-stage axisymmetric vehicles. The multi-stage, parallel-stage, and active-control classes remain in the schema and have no task in this evaluation.

\subsection{Budget-Controlled Evaluation Harness with Dual-Axis Cost (M3)}\label{sec:harness}

The harness exposes a uniform agent-runner interface against which every agent is run on the same task cards. Verification is delegated per task to an external simulator drawn from the tool-interfacing layer (Section~\ref{sec:architecture}).

\subsubsection{Dual-Axis Cost Reporting}
Cost is recorded on two axes for every run. The LLM axis records prompt and completion tokens ($N_t$), including tokens spent on explicit reasoning, and the GPU energy consumed by the model calls ($E_g$). Board power is read on the GPUs that serve the model, with \texttt{nvidia-smi} on the cluster node and \texttt{rocm-smi} on the workstation, and with a pause of 0.5~s between readings. Energy is the trapezoidal integral of these readings over the interval of each model call. It includes the idle draw of those GPUs during the call and excludes the CPU, memory, and cooling of the host. The harness sends one request at a time to a server, so no call shares its interval with another. ScienceAgentBench~\cite{chen2025scienceagentbench} and Kapoor et al.~\cite{kapoor2024ai} establish dollar cost as an evaluation metric. For openly available models served on the authors' hardware, measured energy takes the place of dollars. The simulator axis records the number of simulator calls ($N_s$) and their wall-clock time ($T_s$). SimulCost~\cite{cao2026simulcost} proposes floating-point operations as a platform-independent simulator cost. RocketPy does not expose an operation count, so instead wall-clock time on a stated host is reported. The two axes are reported side by side as two quantities.

\subsubsection{Independent-Axis Budget Ablation}
The ablation combines an LLM-budget sweep at three token-budget points (10k, 50k, 100k), which holds the simulator budget at 10 calls, with a simulator-budget sweep at three call-budget points (5, 10, 20), which holds the LLM budget at 50k tokens. The two sweeps share their center cell (50k tokens, 10 calls), so each agent runs five distinct cells per task and seed. Ablating a budget follows CORE-Bench~\cite{siegel2024core}, which varies a single cost limit, and varying two budgets independently is this study's extension. Budget exceedance is recorded as $\texttt{outcome:fail}$ with $\texttt{reason:budget\_exceeded}$. The harness checks the token budget between turns, so a turn in progress can finish past it. A run whose total tokens exceed the budget is scored as a budget failure even when that turn completed the task. A generator reply without a usable design costs a turn and is returned to the model as feedback, and a planner reply without a usable plan ends the run as a failure. Each generation or repair turn makes at most one simulator call, and the loops stop after twice as many turns as the simulator budget allows calls. In the L10k--S10 and L50k--S5 cells, the 7B, the 72B, and the 4-bit export ran under an earlier fixed limit of eight turns. The turn limit stops loops whose proposals are malformed and do not reach the simulator. It ended three runs of the grid, all of the 7B, one of them under the eight-turn limit. In repair, the simulation of the seeded design counts as one call against the simulator budget. A budget is an allowance, and what a run consumed is reported separately (Section~\ref{sec:results-cost}). The model is not told its token budget, and the thinking allowance of a reasoning model is fixed per call and is not reduced to the budget that remains. The planner sees the nominal simulator budget written on the task card (10 calls) in every cell. The generator's prompt carries the last three attempts in place of the whole history, so the prompt of a single call stays within a few thousand tokens however long the run. The hard-limit count is the primary score throughout, and the count that lets a turn in progress finish is given beside it for comparison.

\subsubsection{Scoring and Uncertainty}
The unit of analysis is the task. Each (task, agent, budget cell) is run under three seeds, and the three runs of one task are not independent observations of the agent's ability across tasks. Pass counts are reported out of 66 runs for transparency, while intervals and comparisons are computed over the 22 tasks of a capability. A task's score is the fraction of its three seeds that pass, an agent's score is the mean over tasks, and the 95\% interval is the percentile interval of that mean when tasks are resampled with replacement (10{,}000 resamples). Two agents are compared by the mean over tasks of their per-task score difference, with an interval obtained by resampling the same tasks for both. With 22 tasks, and 6 to 8 per Mach band, these intervals are wide, and results by Mach band are given as counts without intervals.

\subsection{Failure Analysis from Run Traces (M4)}\label{sec:m4}

Every run saves a trace that holds each role's turns, every model completion, every simulator call with its arguments and result, and every verdict. Three analyses are computed from the traces of all runs, without sampling or manual labels.

The first analysis compares the first proposal with the final outcome. For each generation and repair run, the verdict on the first proposal is scored apart from the run's final outcome. The first proposal is made after the planner's call and before any feedback on a proposal. In repair, it follows the measurements of the seeded design, which are part of the task. The difference between the two scores is the improvement over the course of the iterative workflow on identical tasks, seeds, and prompts, and it combines the effect of the simulator feedback with that of additional attempts and computation. The direct-prompting agent of Section~\ref{sec:experimental} gives the corresponding score outside GAIW's roles.

The second analysis records how runs end. Each run ends in exactly one of seven states, which are a pass, an exhausted simulator budget, an exhausted token budget, an exhausted turn limit, a generator that proposed its previous design again, a generator that abstained, and a malformed reply.

The third analysis detects reversed geometry. An automatic check flags every simulator call whose rocket is assembled in reverse in the simulator's tail-to-nose coordinate frame, with the nose positioned aft of the fins. The check is a comparison of two submitted coordinates, so it is exact for the category it defines.

\section{Experimental Setup}\label{sec:experimental}

\paragraph{Backbones.} Every reported run uses a large language model whose weights are openly downloadable, served on hardware under the authors' control. A reader can repeat the evaluation with the same weights, serving software, and seeds. Batched GPU inference is not bit-for-bit deterministic across server sessions, so such a repetition reproduces the reported statistics and may differ in individual trajectories. Models available only through commercial interfaces are excluded from the reported evaluation, because their weights, serving stacks, and prices change without notice. The harness retains adapters for three commercial providers behind the same agent-runner interface, and no reported result uses them.

In each run, one backbone serves the planner, generator, and critic roles, and the runner is deterministic and calls no model. The planner and critic decode greedily. The generator samples at temperature 0.7 under the run seed, so that repeated seeds measure run-to-run variation. Tokens spent on explicit reasoning count toward the LLM-axis cost and toward the LLM budget of each budget cell. The thinking models (Qwen3.8-27B and Qwen3.5-397B-A17B) depart from this decoding policy, because greedy decoding with thinking enabled can repeat without end. All three of their roles use the thinking-mode sampling recommended on each model card, with temperature 1.0 and 0.6, respectively, top-$p$ 0.95, and top-$k$ 20, under the run seed. Their thinking is returned apart from the answer, each call may spend up to 32{,}768 (Qwen3.8-27B) or 16{,}384 (Qwen3.5-397B-A17B) thinking tokens beyond the answer limit of its role, and they are served with a 64k context window. When a call spends the whole allowance without answering, the thinking is closed with a fixed sentence, and the model is asked for its answer within the role's answer limit, a technique known as budget forcing~\cite{muennighoff2025s1}. The forced answer's tokens count toward the budget.

\paragraph{Backbone Selection.} The primary comparison holds the model family fixed and varies size, using Qwen2.5-Instruct~\cite{qwen2025qwen25} at 7, 32, and 72 billion parameters. Holding the family fixed separates parameter count from training recipe and tokenizer. Qwen2.5 is also one of two openly available families evaluated at two sizes on the engineering-problem benchmark of Zhou et al.~\cite{zhou2026engibench} (also named EngiBench, and distinct from the design framework of Felten et al.~\cite{felten2025engibench}), where the 72-billion-parameter model scores 4.94 and the 7-billion-parameter model 4.34 on the ten-point open-ended modeling level. In addition, a 7-billion-parameter member of the family, trained with reinforcement learning, exceeds the human baseline on RocketBench~\cite{simonds2025llms}. Three further configurations are reported outside the scale series. The vendor's 4-bit export of the 32-billion-parameter model gives a precision comparison. Two models released in 2026 reason explicitly before answering and show how thinking tokens interact with the token budget. They are Qwen3.8-27B~\cite{qwen2026qwen38card}, a dense model close in size to the 32-billion-parameter member of the scale series, and Qwen3.5-397B-A17B~\cite{qwen2026qwen35card}, a mixture-of-experts model.

\paragraph{Null-Action Floor.} The null-action agent is a fixed program that calls no language model and takes the least possible action on every task. It runs through the same harness as the model configurations, and its score is the floor against which all results are read. On reasoning tasks, it returns a constant apogee estimate, the median of the corpus. On generation tasks, it abstains, and on repair tasks, it returns the seeded design unchanged. On generation and repair, the floor is zero by construction, so it checks the tasks and the scoring by confirming that no task passes without a design action. On reasoning, it is a real reference, because a constant guess can fall within tolerance.

\paragraph{Direct-Prompting Comparison.} To measure what GAIW's roles and loop add to a backbone, a direct-prompting agent runs the same backbone and sampling settings outside them. It makes one generator call with the generator's own task information, design format, and rules, without the planner's plan, the critic, or any simulator feedback on a proposal. The single design is simulated once and judged by the same pass rule. In repair, it still receives the measurements of the seeded design, which are part of the task. It was run on generation and repair tasks in the center cell (132 runs per backbone) for the three scale-series backbones and Qwen3.5-397B-A17B.

\paragraph{Serving.} Models are served by vLLM~\cite{kwon2023vllm} through an OpenAI-compatible interface on two hosts. The first host is a workstation with six AMD GPUs (24~GB each). On it, each model is served on a single GPU, and a model that exceeds one GPU runs in the model vendor's 4-bit GPTQ export. The second host is a compute node with eight NVIDIA GPUs (141~GB each) in the SAIDIE cluster at Colorado State University. On it, dense models are served in bfloat16 with tensor parallelism, and the mixture-of-experts model runs in the vendor's FP8 export. Table~\ref{tab:backbones} lists the precision, context window, host, GPU count, and vLLM version of every backbone. In the table, W denotes the workstation (AMD GPUs, ROCm) and H the cluster node (NVIDIA GPUs, CUDA), and the parameter count of the mixture-of-experts model is given as total/active. GPU energy is metered only on the GPUs that serve the model under evaluation, and energy is compared within a host only.

\begin{table}[hbt!]
\caption{\label{tab:backbones} Backbones, precision, and serving configuration.}
\centering
\footnotesize
\setlength{\tabcolsep}{4pt}
\begin{tabular}{llccccc}
\hline
Model & Parameters & Architecture & Reasoning & Precision, context & Host (GPUs) & vLLM \\
\hline
\multicolumn{7}{l}{\emph{Scale series}} \\
Qwen2.5-7B-Instruct  & 7.6B     & dense & no  & bfloat16, 32k   & W (1) & 0.8.5 \\
Qwen2.5-32B-Instruct & 32.5B    & dense & no  & bfloat16, 32k   & H (1) & 0.23.0 \\
Qwen2.5-72B-Instruct & 72.7B    & dense & no  & bfloat16, 32k   & H (2) & 0.23.0 \\
\multicolumn{7}{l}{\emph{Precision comparison}} \\
Qwen2.5-32B-Instruct & 32.5B    & dense & no  & GPTQ 4-bit, 8k  & W (1) & 0.11.2 \\
\multicolumn{7}{l}{\emph{Reasoning models}} \\
Qwen3.8-27B          & 27B      & dense\textsuperscript{a} & yes & bfloat16, 64k & H (1) & 0.23.0 \\
Qwen3.5-397B-A17B    & 397B/17B & MoE   & yes & FP8, 64k        & H (4) & 0.23.0 \\
\multicolumn{7}{l}{\emph{Floor}} \\
Null-action          & --      & --   & -- & --             & CPU   & -- \\
\hline
\multicolumn{7}{l}{\textsuperscript{a}Hybrid linear and full attention.} \\
\end{tabular}
\end{table}

\paragraph{Verifier.} Every reported run is verified by RocketPy 1.12.1 through the tool-interfacing layer. A simulation that does not finish within 45~s of wall-clock time is stopped and returns no flight data, and the call still counts against the simulator budget.

\paragraph{Seeds.} Each (task $\times$ agent $\times$ budget cell) is run under three seeds (1, 2, 3), held constant across agents to support paired comparisons.

\paragraph{Task Suite.} The suite holds 66 procedurally generated tasks, 22 per capability, covering 11 of the 12 (Mach $\times$ motor) cells in the standard-axisymmetric geometry class. With five budget cells and three seeds, each agent completes 990 runs. The three hand-written apogee-prediction runs reported in the extended abstract were a preliminary check of the pipeline, and the full grid reported here supersedes them.

\paragraph{Cost Posture.} No commercial service is used, so no dollars are paid to a model provider. Inference still has a cost. Each run records its tokens and the energy drawn by the serving GPUs, and those measurements are the reported LLM-axis cost. The simulator axis records calls and wall-clock time.

\paragraph{Data Availability.} The run logs, task cards, prompts, and analysis outputs of this study are available on GitHub at \url{https://github.com/bankh/AIAA_SciTech_2027_GAIW_RocketPy}.

\section{Results}\label{sec:results}

\begin{table}[!t]
\caption{\label{tab:grid} Passing runs out of 66 per capability and budget cell (L = LLM-token budget, S = simulator-call budget).}
\centering
\small
\begin{tabular}{llccccc}
\hline
Capability & Backbone & L50k--S10 (center) & L10k--S10 & L100k--S10 & L50k--S5 & L50k--S20 \\
\hline
Generation & Null-action         & 0  & 0  & 0  & 0  & 0  \\
           & Qwen2.5-7B          & 0  & 0  & 0  & 0  & 1  \\
           & Qwen2.5-32B         & 43 & 8  & 43 & 14 & 51 (52) \\
           & Qwen2.5-72B         & 51 & 26 (30) & 51 & 35 & 54 \\
           & Qwen3.8-27B         & 24 (49) & 0 (24) & 51 (58) & 24 (49) & 24 (49) \\
           & Qwen3.5-397B-A17B   & 48 (52) & 1 (5) & 63 & 48 (52) & 48 (52) \\
           & Qwen2.5-32B, 4-bit\textsuperscript{a} & 7  & 4  & 10 & 2  & 13 (14) \\
Repair     & Null-action         & 0  & 0  & 0  & 0  & 0  \\
           & Qwen2.5-7B          & 4  & 2 (4) & 4  & 4  & 6  \\
           & Qwen2.5-32B         & 57 & 37 (39) & 57 & 39 & 63 \\
           & Qwen2.5-72B         & 65 & 52 (58) & 65 & 58 & 65 \\
           & Qwen3.8-27B         & 64 (66) & 0 (63) & 66 & 64 (66) & 64 (66) \\
           & Qwen3.5-397B-A17B   & 66 & 54 & 66 & 65 & 66 \\
           & Qwen2.5-32B, 4-bit\textsuperscript{a} & 66 & 46 (61) & 66 & 58 & 66 \\
Reasoning  & Null-action         & 12 & 12 & 12 & 12 & 12 \\
           & Qwen2.5-7B          & 12 & 12 & 12 & 12 & 12 \\
           & Qwen2.5-32B         & 13 & 13 & 13 & 13 & 13 \\
           & Qwen2.5-72B         & 0  & 0  & 0  & 0  & 0  \\
           & Qwen3.8-27B         & 34 & 0 (34) & 34 & 33 & 34 \\
           & Qwen3.5-397B-A17B   & 2  & 1 (2) & 2 & 2 & 2 \\
           & Qwen2.5-32B, 4-bit\textsuperscript{a} & 12 & 12 & 12 & 12 & 13 \\
\hline
\multicolumn{7}{l}{\textsuperscript{a}Precision comparison outside the scale series.} \\
\end{tabular}
\end{table}

\begin{figure}[!t]
\centering
\includegraphics[width=\linewidth]{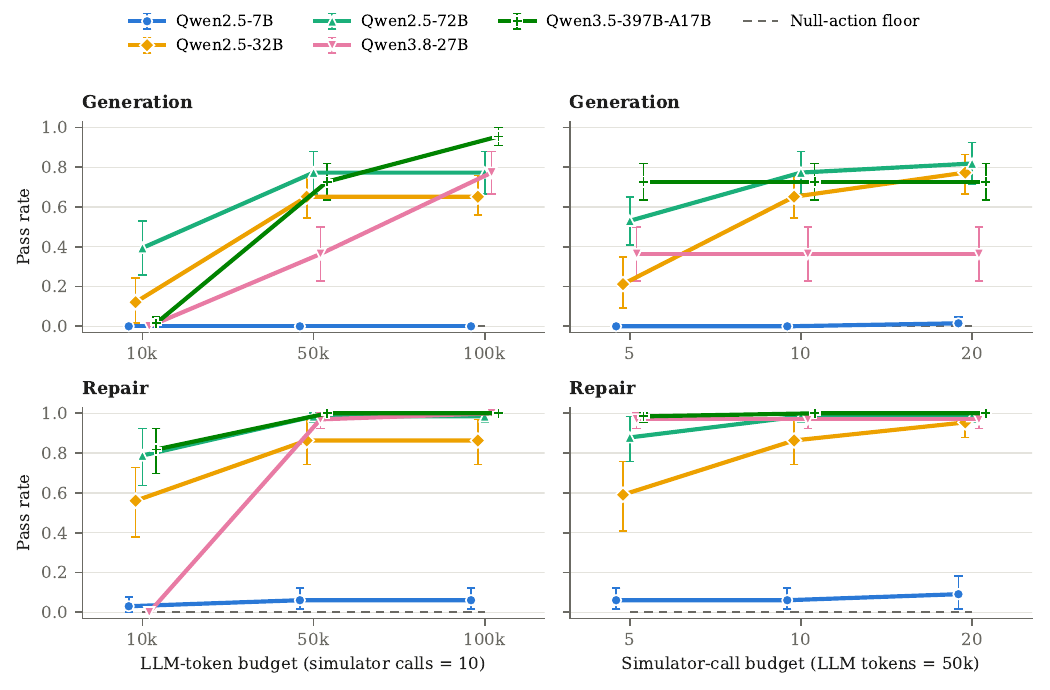}
\caption{\label{fig:ablation} Pass rate against the LLM-token budget and the simulator-call budget in the budget ablation.}
\end{figure}

The three scale-series backbones of Table~\ref{tab:backbones}, the 4-bit export of the 32B, and the two reasoning models each completed the full grid of 990 runs (66 tasks $\times$ 3 seeds $\times$ 5 budget cells), for 5{,}940 model runs in total. The null-action agent completed the same 990 runs on a CPU. The direct-prompting agent completed 132 center-cell runs (generation and repair) on each of four backbones. A model reply that holds no usable design or plan is scored as the model's failure. Only infrastructure faults, such as a lost model server or a simulator that does not answer, were recorded as errors and repeated, and no reported run ends in an error. Table~\ref{tab:grid} gives the pass counts in all five budget cells, and Fig.~\ref{fig:ablation} plots generation and repair as budget curves. Each count is out of 66 runs (22 tasks $\times$ 3 seeds). Both apply the token budget as a hard limit, and Table~\ref{tab:grid} adds in parentheses the count obtained when a turn in progress may finish past the budget, wherever the two differ. Repair is scored by its pass rule, which excludes the declared apogee-change limit (Section~\ref{sec:results-repair}). The generation counts in the table and the generation curves in the figure are free-drag results, because the pass rule left the drag coefficients to the model. Section~\ref{sec:results-drag} gives the counts that remain when the task's drag is put back. The 4-bit export of the 32B, served on the workstation with an 8k context, is a precision comparison outside the scale series. In Fig.~\ref{fig:ablation}, each point holds 66 runs, the other budget is held at its center value, the bars are 95\% bootstrap intervals with tasks resampled, and the dashed line is the null-action floor. The 4-bit export is omitted from the figure and appears in Table~\ref{tab:grid}.

\subsection{Apogee Prediction (Reasoning)}\label{sec:results-reasoning}

With the simulator withheld, five of the six configurations show no clear pass-rate advantage over a constant guess under the 10\% tolerance. The null-action agent answers every task with 1{,}400~m, the median of the simulated apogees of the 22 tasks, and falls within the 10\% tolerance on 4 of 22 tasks (12 of 66 runs). This constant uses knowledge of the answers that no model has, which makes it a demanding floor. For the greedy planners, the three seeds are not replicates, and the task count is the informative one. The 7B also passes 4 tasks, on a different set, and one task is common to the 7B, the 32B, and the floor. The 32B passes 13 of 66 runs, on 5 tasks in at least one seed and on 4 in every seed. The 72B passes none, and Qwen3.5-397B-A17B passes 2 of 66 runs in the center cell. The median absolute errors are 47\% for the floor, 40\%, 29\%, and 442\% for the 7B, 32B, and 72B, and 136\% for Qwen3.5-397B-A17B. The 72B's median prediction is 5.4 times the simulated apogee.

The saved replies explain the 72B's result. Across the 22 tasks, it returns only two values. It answers 1{,}200~m for six tasks (all four A--H tasks and the two subsonic I--J tasks) and 12{,}000~m for the other sixteen, an overprediction on every task by a factor of 1.3 to 15.7. Its rationales contain no calculation, and a typical one reads, ``The predicted apogee is based on the impulse delivered by the motor and the estimated drag forces acting on the rocket during ascent''. The prompt asks for meters above the launch site, and the saved answers alone do not establish why the model returned these two values. They are consistent with a coarse guess by motor size, in which the larger guess is ten times the smaller. The other Qwen2.5 configurations behave the same way with better-placed guesses. The 7B returns five distinct values over the 22 tasks (1{,}200~m for sixteen of them), the 32B three (1{,}200, 1{,}500, and 2{,}500~m), and the 4-bit export two. The two reasoning models return 54 and 59 distinct values over their center-cell runs. Because the reply format places the number before the rationale, a model without a separate thinking phase commits to its number before writing any reasoning. The weak predictions of the Qwen2.5 configurations are specific to this prompt, and a prompt that asks for the calculation first may give a different result.

Qwen3.8-27B is the exception. It passes 34 of 66 center-cell runs. Its median absolute error is 6.1\% over the 60 runs that returned a numerical prediction. Five replies were malformed, and one more held no number, and all six count as failures in the 34 of 66. Every other configuration returned a number in all 66 runs. Its task-level rate exceeds the floor's by 0.33 (95\% interval 0.14 to 0.53). Over the grid, it passes at least once on 19 of 22 tasks. Each prediction costs it a median of 34{,}978 tokens, 33{,}792 of them for thinking, against about 1{,}000 tokens for a Qwen2.5 backbone. At the 10k-token budget, every one of its reasoning runs exceeds the budget and fails, and 34 would pass if the turn in progress were allowed to finish.

A reasoning run is one planner call, and for the Qwen2.5 backbones (about 1{,}000 tokens) neither budget binds, so the count does not change with the budget cell. Their planner decodes greedily, and a backbone returned the same prediction for a task under every seed and cell, with two exceptions. On one supersonic task, the 32B predicted 1{,}200~m under seed 1 (a pass) and 1{,}500~m under seeds 2 and 3 (a fail) in every cell, which gives it 13 passing runs in place of 12. The 4-bit export returned a different, passing prediction in one run of the L50k--S20 cell. For this reason, all reasoning counts in Table~\ref{tab:grid} are runs out of 66, and the task-level score is the mean over tasks of the fraction of seeds passing. That score is 0.18 for the floor and the 7B and 0.20 for the 32B, each with a 95\% interval of about 0.05 to 0.36, and 0.52 (0.39 to 0.65) for Qwen3.8-27B. The reasoning models sample in every role, and Qwen3.5-397B-A17B passes 9 of its 330 reasoning runs, spread over two tasks.

\subsection{First Proposal Against Final Outcome in Generation and Repair}\label{sec:results-first}

Table~\ref{tab:first} gives three scores for the center cell. The first is a single direct prompt outside GAIW's roles, which is one generator call without planner, critic, or feedback. The second is the first proposal inside GAIW, and the third is the final outcome of the GAIW run. The table lists passing runs out of 66, the number of tasks out of 22 with at least one passing seed, the task-level pass rate with its 95\% interval (tasks resampled), and the median number of proposals in passing runs. For generation, the two columns headed ``task drag'' count the first proposals and the accepted designs that pass when simulated again with the task's own drag coefficients and inertia (Section~\ref{sec:results-drag}). All other generation columns, including the task counts and the rates, are free-drag counts. The direct prompt was not run for Qwen3.8-27B and the 4-bit export. In generation, a direct prompt passes in 0 or 1 of 66 runs on all four backbones tested, and the first proposal inside GAIW passes in 2 of 66 runs for the 32B and the 72B and in 4 for Qwen3.5-397B-A17B. After iteration on simulator feedback, the same runs end with 43, 51, and 48 passes, and every one of the 22 tasks is solved in at least one seed. The gain of the full GAIW run over the direct prompt, in task-level rate, is 0.64 for the 32B (95\% interval 0.53 to 0.74), 0.77 for the 72B (0.67 to 0.88), and 0.71 for Qwen3.5-397B-A17B (0.61 to 0.82). A passing 72B run needs a median of 4 proposals, and a passing 32B run a median of 7. For these models, the single-proposal results agree with Section~\ref{sec:results-reasoning}, since a model that cannot predict apogee within 10\% rarely places a design within the apogee tolerance without a simulation.

Qwen3.8-27B again differs. Its first proposal passes in 24 of 66 generation runs, on 14 of 22 tasks. At the center budget, those 24 are all of its passes. Each further proposal costs it tens of thousands of thinking tokens (a median of 69{,}424 tokens per run), so its other 42 runs end at the token budget, 25 of them on a later proposal that passed only after the budget was exceeded. It is the one configuration that predicts apogee well, and the one whose first proposal often passes. Only 4 of those 24 accepted designs keep both drag coefficients between 0.4 and 0.6 (Section~\ref{sec:results-drag}), so most of its first-proposal passes also rest on the drag values it chose.

In repair, the first proposal already follows the measurements of the seeded design, and it succeeds far more often. It passes in 12 of 66 runs for the 32B, 29 for the 72B, 54 for Qwen3.5-397B-A17B, and 63 for Qwen3.8-27B, rising to 57, 65, 66, and 64 at the end of the run. A direct prompt, which also sees those measurements, passes in 5, 24, and 52 runs for the 32B, the 72B, and Qwen3.5-397B-A17B, slightly below the first proposal inside GAIW in each case. Returning the seeded design unchanged passes none. The 7B passes no direct-prompt run in either capability and abstains in 55 of its 66 direct generation runs.

\begin{table}[hbt!]
\caption{\label{tab:first} Direct prompt, first proposal, and final outcome in the center cell (L50k--S10).}
\centering
\small
\setlength{\tabcolsep}{4pt}
\begin{tabular}{llccccccccc}
\hline
 & & Direct & \multicolumn{3}{c}{First proposal} & \multicolumn{4}{c}{Final outcome} & Proposals \\
Capability & Backbone & runs & runs & tasks & task drag & runs & tasks & rate [95\% interval] & task drag & to pass \\
\hline
Generation & Qwen2.5-7B          & 0   & 0  & 0  & 0  & 0  & 0  & 0.00 & 0   & -- \\
           & Qwen2.5-32B         & 1   & 2  & 1  & 2  & 43 & 22 & 0.65 [0.55, 0.76] & 2   & 7 \\
           & Qwen2.5-72B         & 0   & 2  & 2  & 6  & 51 & 22 & 0.77 [0.67, 0.88] & 16  & 4 \\
           & Qwen3.8-27B         & -- & 24 & 14 & 4  & 24 & 14 & 0.36 [0.23, 0.50] & 3   & 1 \\
           & Qwen3.5-397B-A17B   & 1   & 4  & 4  & 5  & 48 & 22 & 0.73 [0.64, 0.82] & 12  & 3 \\
           & Qwen2.5-32B, 4-bit  & -- & 1  & 1  & 1  & 7  & 6  & 0.11 [0.03, 0.20] & 1   & 5 \\
Repair     & Qwen2.5-7B          & 0   & 0  & 0  & -- & 4  & 4  & 0.06 [0.02, 0.12] & -- & 3.5 \\
           & Qwen2.5-32B         & 5   & 12 & 5  & -- & 57 & 21 & 0.86 [0.74, 0.97] & -- & 3 \\
           & Qwen2.5-72B         & 24  & 29 & 12 & -- & 65 & 22 & 0.98 [0.95, 1.00] & -- & 2 \\
           & Qwen3.8-27B         & -- & 63 & 22 & -- & 64 & 22 & 0.97 [0.92, 1.00] & -- & 1 \\
           & Qwen3.5-397B-A17B   & 52  & 54 & 21 & -- & 66 & 22 & 1.00 & -- & 1 \\
           & Qwen2.5-32B, 4-bit  & -- & 12 & 4  & -- & 66 & 22 & 1.00 & -- & 3 \\
\hline
\end{tabular}
\end{table}

Backbones can be compared in task-level rate. In the center cell, the 32B exceeds the 7B by 0.65 in generation (95\% interval 0.56 to 0.76) and by 0.80 in repair (0.67 to 0.91). The step from the 32B to the 72B is smaller, and for generation, 22 tasks do not resolve it. The difference is $+0.12$ ($-0.03$ to $+0.27$), with the 72B ahead on 9 tasks and behind on 6. For repair, the same step is $+0.12$ (0.02 to 0.26). At the 10k-token budget, the 72B's generation lead over the 32B is $+0.27$ (0.14 to 0.41).

\subsection{The Declared Apogee Limit in Repair}\label{sec:results-repair}

The repair pass rule checks stability, dry mass, and the absence of regressions, and it leaves out the declared limit of a 25\% change in apogee. Across all five cells, the six model configurations produced 1{,}455 accepted repairs. In 1{,}393 of them the apogee of the accepted design differs from that of the seeded design by at most 14.2\%, with a median below 0.1\%. The other 62 all belong to one task. Its seeded design has a static margin of $-1.96$ calibers and reaches only 148~m above the launch site, and every accepted repair of it, from every backbone, flies to about 920~m, a change of 520\%. The limit is defined relative to the flight of an unstable design, and on this task no accepted repair satisfied both the limit and the stability condition. A retrospective rescoring of the saved final designs against the limit removes 3 passes from each center-cell repair count of the 32B, 72B, Qwen3.8-27B, Qwen3.5-397B-A17B, and 4-bit configurations (leaving 54, 62, 61, 63, and 63) and none from the 7B's. This rescoring counts saved designs that also satisfy the limit. It differs from an experiment with the limit in the pass rule, in which a run would have rejected the accepted design and could have continued searching. The repair results in this paper establish that the seeded failure was resolved within the mass limit and without regressions, and compliance with the apogee limit on that one task remains open. As an example of a typical repair, on a subsonic K--M task with a seeded static margin of $-0.55$ calibers the 72B first enlarged the fins (root chord 0.272 to 0.32~m, span 0.079 to 0.12~m) to a margin of $+1.14$, which failed the check. A second enlargement (0.35~m, 0.15~m) reached $+1.94$ and passed.

\subsection{Drag Coefficients Set by the Model in Generation}\label{sec:results-drag}

The generation pass rule checks apogee, static margin, dry mass, and rail-exit velocity. It leaves the two drag coefficients unconstrained, and the generator supplies them as part of the airframe block (Appendix). The task gives the generator no drag value and no rule about one, so this is a gap in the task definition, and no rule was evaded. A drag coefficient is nevertheless determined by the vehicle's shape, which removes it from the free design choices, and the task generator draws each one between 0.4 and 0.6. The saved designs show that the models treated the coefficients as a lever. Across all five cells, the six configurations produced 744 accepted generation designs. In 526 of them, the run changed a drag coefficient between proposals. Both coefficients lie between 0.4 and 0.6 in 172 of the 744. At least one is below 0.4 in 300 (below 0.2 in 102), and at least one is above 0.6 in 272. Accepted values range from 0.00 to 2.20. In the center cell, the accepted designs with both coefficients between 0.4 and 0.6 number 5 of the 32B's 43, 17 of the 72B's 51, 4 of Qwen3.8-27B's 24, 15 of Qwen3.5-397B-A17B's 48, and none of the 4-bit export's 7. The inertia is unconstrained in the same way, and accepted designs carry values far from the reference design's (a median of 1\% to 3\% of the reference for four configurations).

These figures are a retrospective count of saved final designs. An experiment with the coefficients fixed could give a different result, because a run that could not change drag might reach the target by another route or fail to reach it. The generation counts in this paper establish that a model steered the simulated flight to the specification with every field it was given. For most accepted designs, those fields included the drag coefficients, so whether an airframe geometry meeting the specification was found remains open. Repair is little affected. The drag coefficients are unchanged in 1{,}415 of the 1{,}455 accepted repairs, and the 40 exceptions all come from Qwen3.8-27B.

To measure how much generation success rests on the free drag values, all 744 accepted generation designs were simulated again with the task's own drag coefficients and inertia in place of the model's, and scored with the same pass rule. No model is called in this step. As a check, all of them pass again when simulated exactly as saved. With the task's drag, the accepted designs that still pass in the center cell number 2 of the 32B's 43, 16 of the 72B's 51, 3 of Qwen3.8-27B's 24, 12 of Qwen3.5-397B-A17B's 48, and 1 of the 4-bit export's 7. Putting back the inertia as well changes none of these counts. Table~\ref{tab:taskdrag} gives both counts in all five budget cells. A second count, over the center-cell runs, asks whether any design proposed during a run, including those before the accepted one, passes with the task's drag. Counting only proposals made within the token budget, this holds in 2 of 66 center-cell runs for the 7B, 5 for the 32B, 19 for the 72B, 4 for Qwen3.8-27B, 16 for Qwen3.5-397B-A17B, and 1 for the 4-bit export. The same re-simulation of single proposals gives, for the first proposal inside GAIW, 2 of 66 runs for the 32B, 6 for the 72B, 4 for Qwen3.8-27B, and 5 for Qwen3.5-397B-A17B, and for the direct prompt 6, 6, and 5 for the 32B, the 72B, and Qwen3.5-397B-A17B.

These re-simulated counts are the generation result this paper relies on, and the free-drag counts are reported beside them. They measure the sensitivity of saved designs to replacing their drag coefficients. They do not estimate the success rate of agents operating with fixed drag throughout, which only a run with the drag coefficients fixed can show. That run is prepared and has not been performed. On re-simulation, more of the 72B's accepted designs pass than of its first proposals (16 against 6), and the same holds for Qwen3.5-397B-A17B (12 against 5), by a far smaller margin than the free-drag counts suggest. For the 32B, the two counts are equal (2 against 2).

The gap was unintended. The generation task definition left the drag coefficients unspecified, and this was found after the grid had finished, by auditing every accepted design. It is an instance of the problem this paper sets out to address, in which a pass rate that does not state what was measured can mislead, here by a factor of about three for the best scale-series model.

\begin{table}[hbt!]
\caption{\label{tab:taskdrag} Passing generation runs out of 66 with drag free, and those whose accepted design still passes with the task's drag.}
\centering
\small
\begin{tabular}{lccccc}
\hline
Backbone & L50k--S10 (center) & L10k--S10 & L100k--S10 & L50k--S5 & L50k--S20 \\
\hline
Qwen2.5-7B          & 0 / 0   & 0 / 0  & 0 / 0   & 0 / 0   & 1 / 0   \\
Qwen2.5-32B         & 43 / 2  & 8 / 1  & 43 / 2  & 14 / 1  & 51 / 2  \\
Qwen2.5-72B         & 51 / 16 & 26 / 9 & 51 / 16 & 35 / 11 & 54 / 17 \\
Qwen3.8-27B         & 24 / 3  & 0 / 0  & 51 / 7  & 24 / 3  & 24 / 3  \\
Qwen3.5-397B-A17B   & 48 / 12 & 1 / 1  & 63 / 13 & 48 / 12 & 48 / 12 \\
Qwen2.5-32B, 4-bit  & 7 / 1   & 4 / 2  & 10 / 0  & 2 / 0   & 13 / 0  \\
\hline
\end{tabular}
\end{table}

\subsection{Budgets}\label{sec:results-budgets}

Tightening either budget lowers the 72B generation count, from 51 to 26 at 10k tokens and to 35 at five simulator calls (Fig.~\ref{fig:ablation}). Repair falls to 52 and 58 for the 72B and to 37 and 39 for the 32B. Raising the token budget to 100k changes nothing for the 72B, whose center-cell runs never reach it. Raising the simulator budget to 20 calls lifts the 72B to 54. The 32B gains most from the simulator budget. Its generation count rises from 14 to 43 to 51 at 5, 10, and 20 calls, and from 8 to 43 between 10k and 50k tokens, with no further gain at 100k. The 7B passes one generation run across all five cells.

Qwen3.5-397B-A17B thinks before every answer, and the thinking counts against the token budget. At 10k tokens, it passes 1 generation run, against 8 for the 32B and 26 for the 72B, because 65 of its 66 runs exceed the budget. At 50k tokens, it passes 48, three fewer than the 72B, and at 100k, it passes 63, the highest count in the grid. These are free-drag counts. With the task's drag put back (Table~\ref{tab:taskdrag}), 1, 12, and 13 of its accepted designs still pass at 10k, 50k, and 100k tokens against the 72B's 9, 16, and 16, so it still gains from a larger token budget and no longer overtakes the 72B. For the free-drag scores, in task-level rate, the 72B leads it by 0.38 at 10k tokens (95\% interval 0.26 to 0.50), the two are not separated at 50k ($+0.05$, with an interval of $-0.11$ to $+0.18$), and it leads the 72B by 0.18 at 100k (0.08 to 0.30). Its generation count does not change across the simulator sweep (48 at 5, 10, and 20 calls) because the token budget ends all 18 of its failing center-cell runs. When a turn in progress may finish past the budget, four of these pass. In 10 runs of the grid, the planner spent its whole thinking allowance without answering, and with budget forcing, all ten returned an answer.

Qwen3.8-27B thinks longer still, with an allowance of 32{,}768 tokens per call, and is the most budget-sensitive configuration. At 10k tokens, it passes no run in any capability. Every one of its runs at this budget exceeded it. Its allowance for one call is more than three times the 10k run budget, the allowance is not reduced to the remaining budget, and the model is not told the budget, so a single call can exceed it. The 10k results of the reasoning models show what fixed thinking allowances cost under a hard token budget, and how those models would perform with thinking limited to fit is a separate question. The two reasoning models also have different allowances (32{,}768 and 16{,}384 tokens) and are not directly comparable with each other. At 50k tokens it passes 24 generation runs, and at 100k it passes 51, level with the 72B (difference 0.00, with an interval of $-0.11$ to $+0.12$) and below Qwen3.5-397B-A17B's 63. Like the larger reasoning model, it is unaffected by the simulator budget, because the token budget ends every one of its failing generation and repair runs. Repair needs fewer calls, and it passes 64 of 66 runs at 50k tokens and 66 at 100k.

\subsection{How Runs End and Reversed Geometry}\label{sec:results-failures}

Table~\ref{tab:endings} gives the end state of every center-cell generation and repair run (66 per row), with reversed-geometry counts over all simulator calls of those runs. ``No change'' means that the generator proposed its previous design again. One 7B generation run, not shown in a column, ended at the turn limit after malformed proposals. Failing runs of the 32B end at the simulator budget, and those of the two reasoning models end at the token budget. The 72B's failing generation runs end mostly because the generator proposes its previous design again (11 of 15). The 7B abstains in 47 of 66 generation runs, stating that the fixed motor cannot meet the target, although every task was solved by a larger backbone. In repair, it exhausts the simulator budget (38) or proposes no change (24).

\begin{table}[hbt!]
\caption{\label{tab:endings} End state of center-cell runs and reversed-geometry counts over their simulator calls.}
\centering
\small
\setlength{\tabcolsep}{4pt}
\begin{tabular}{llcccccccc}
\hline
 & & & \multicolumn{2}{c}{Budget exhausted} & No & & \multicolumn{3}{c}{Simulator calls} \\
Capability & Backbone & Pass & simulator & tokens & change & Abstain & total & reversed & rev., timed out \\
\hline
Generation & Qwen2.5-7B          & 0  & 15 & 0  & 3  & 47 & 235 & 199 & 143 \\
           & Qwen2.5-32B         & 43 & 23 & 0  & 0  & 0  & 510 & 30  & 29  \\
           & Qwen2.5-72B         & 51 & 4  & 0  & 11 & 0  & 297 & 0   & 0   \\
           & Qwen3.8-27B         & 24 & 0  & 42 & 0  & 0  & 107 & 0   & 0   \\
           & Qwen3.5-397B-A17B   & 48 & 0  & 18 & 0  & 0  & 187 & 0   & 0   \\
           & Qwen2.5-32B, 4-bit  & 7  & 58 & 0  & 1  & 0  & 623 & 522 & 426 \\
Repair     & Qwen2.5-7B          & 4  & 38 & 0  & 24 & 0  & 504 & 0   & 0   \\
           & Qwen2.5-32B         & 57 & 9  & 0  & 0  & 0  & 346 & 0   & 0   \\
           & Qwen2.5-72B         & 65 & 0  & 0  & 1  & 0  & 230 & 0   & 0   \\
           & Qwen3.8-27B         & 64 & 0  & 2  & 0  & 0  & 136 & 0   & 0   \\
           & Qwen3.5-397B-A17B   & 66 & 0  & 0  & 0  & 0  & 152 & 0   & 0   \\
           & Qwen2.5-32B, 4-bit  & 66 & 0  & 0  & 0  & 0  & 263 & 0   & 0   \\
\hline
\end{tabular}
\end{table}

Most of the 7B's generation calls submit a rocket assembled in reverse, with the nose aft of the fins in the simulator's tail-to-nose frame. This occurs in 199 of 235 center-cell calls, in 56 of its 66 runs. Of these, 143 exceed the simulator's 45~s limit and return no flight data, yet each consumes a simulator call. The 4-bit export of the 32B does the same in 522 of 623 calls, 426 of which time out, and exhausts the simulator budget in 58 of its 59 failing runs. The bfloat16 32B submits 30 reversed designs in 510 calls, confined to 3 runs, and the 72B and the two reasoning models submit none. No repair call is reversed, because a repair patches a seeded design whose geometry is already valid.

The 7B's abstentions are largely downstream of this failure. Of its 47 abstaining generation runs, 40 abstain after a reversed design, 20 of them after a reversed call that timed out and 20 after a reversed call that returned the flight data of the reversed rocket. Seven abstain after a design that was not reversed. When a simulation times out, the harness reports only that the 45~s limit was exceeded and gives no cause, so the model receives nothing that points to the geometry. This behavior belongs to the harness.

The two configurations with frequent reversed designs are also the two served on the workstation, with older vLLM versions and, for the 4-bit export, an 8k context (Table~\ref{tab:backbones}). Every other configuration ran on the cluster node, so the grid alone cannot separate model from serving stack. The direct-prompting runs give a partial check, because all four of their backbones, the 7B included, were served on the cluster node with vLLM 0.23.0, the three Qwen2.5 models in bfloat16 and Qwen3.5-397B-A17B in FP8. There, the 7B abstains in 55 of 66 generation runs, and all 11 designs it does submit are reversed, 10 of them timing out. The 32B, 72B, and Qwen3.5-397B-A17B submit 66 designs each, and none is reversed. The 7B's reversed geometry thus appears on both hosts and both vLLM versions. The cluster evidence is small and of a different kind from the grid, since it consists of 11 submitted designs from direct-prompt runs outside GAIW's loop. For the 4-bit export, no such check exists. It ran only on the workstation, and its reversed designs cannot be attributed to quantization, context length, or serving stack separately. The 8k context itself was not exceeded by the growing run, since each generator prompt carries only the last three attempts. The same check applies to the first step of the scale series, which crosses hosts. On the cluster node, the 7B passes none of its 132 direct-prompt runs, as it passes 4 of its 132 center-cell generation and repair runs inside GAIW on the workstation.

The 4-bit export generates a passing design in 7 of 66 center-cell runs against 43 for the bfloat16 32B (task-level difference 0.55, with a 95\% interval of 0.44 to 0.65). It passes more repair runs than the bfloat16 model (66 against 57), and the 10k-token budget removes 20 passes from each (46 against 37). The two configurations also differ in context window, serving software, and GPU vendor, so the generation gap cannot be attributed to quantization alone.

\subsection{Results by Mach Band}\label{sec:results-regime}

Table~\ref{tab:regime} splits the center-cell counts by Mach band. Its generation counts are free-drag counts. The subsonic, transonic, and supersonic bands hold 8, 8, and 6 tasks per capability, which gives 24, 24, and 18 runs. Generation is highest in the subsonic band for every backbone that passes any run. The 72B, for example, passes 22 of 24 subsonic runs, 17 of 24 transonic runs, and 12 of 18 supersonic runs. Repair by the 32B drops in the supersonic band (11 of 18) while the 72B and the reasoning models stay at or near every run. Qwen3.8-27B's apogee predictions pass in all three bands (14 of 24, 10 of 24, 10 of 18). Each band holds 6 to 8 tasks, so these differences are descriptive.

\begin{table}[hbt!]
\caption{\label{tab:regime} Passing runs by Mach band in the center cell (L50k--S10).}
\centering
\small
\begin{tabular}{llccc}
\hline
Capability & Backbone & Subsonic (/24) & Transonic (/24) & Supersonic (/18) \\
\hline
Generation & Qwen2.5-7B          & 0  & 0  & 0  \\
           & Qwen2.5-32B         & 19 & 14 & 10 \\
           & Qwen2.5-72B         & 22 & 17 & 12 \\
           & Qwen3.8-27B         & 13 & 5  & 6  \\
           & Qwen3.5-397B-A17B   & 20 & 15 & 13 \\
           & Qwen2.5-32B, 4-bit  & 5  & 0  & 2  \\
Repair     & Qwen2.5-7B          & 1  & 3  & 0  \\
           & Qwen2.5-32B         & 23 & 23 & 11 \\
           & Qwen2.5-72B         & 23 & 24 & 18 \\
           & Qwen3.8-27B         & 24 & 23 & 17 \\
           & Qwen3.5-397B-A17B   & 24 & 24 & 18 \\
           & Qwen2.5-32B, 4-bit  & 24 & 24 & 18 \\
Reasoning  & Null-action         & 3  & 3  & 6  \\
           & Qwen2.5-7B          & 3  & 6  & 3  \\
           & Qwen2.5-32B         & 0  & 6  & 7  \\
           & Qwen2.5-72B         & 0  & 0  & 0  \\
           & Qwen3.8-27B         & 14 & 10 & 10 \\
           & Qwen3.5-397B-A17B   & 2  & 0  & 0  \\
           & Qwen2.5-32B, 4-bit  & 0  & 6  & 6  \\
\hline
\end{tabular}
\end{table}

\subsection{Measured Consumption}\label{sec:results-cost}

Table~\ref{tab:cost} reports what center-cell runs consumed, as distinct from what the budget allowed. Values are medians over 66 runs. $N_t$ counts prompt and completion tokens together, and the next column gives the completion tokens alone, which include thinking tokens. The split matters for energy, because generated tokens cost far more than prompt tokens. Qwen3.8-27B, whose tokens are almost all generated, draws several times the energy per token of the 32B on the same host. Simulator calls in repair include the simulation of the seeded design. The per-passing-run columns divide the total over all 66 runs by the number of passing runs. For generation, they use free-drag passes. Energy is comparable only within a host, marked W (workstation) or H (cluster node) as in Table~\ref{tab:backbones}. The 72B reaches its generation result with a median of 9{,}928 tokens and 4 simulator calls per run, far below the 50k-token allowance, and it spends fewer tokens per passing run (15{,}992) than the 32B (36{,}889), which needs about twice as many proposals. Qwen3.5-397B-A17B uses a median of 35{,}758 tokens per generation run, 29{,}759 of them thinking, and 234~kJ of GPU energy, about eight times the 72B's 30~kJ on the same host. Qwen3.8-27B uses 69{,}424 tokens, 62{,}292 of them thinking, and 565~kJ, about nineteen times the 72B's energy, although it runs on one GPU and the 72B on two. Simulator time is negligible for designs that fly (about 0.1 to 0.3~s per call) and dominant for the configurations that submit reversed designs, with a median of 429~s per generation run for the 4-bit export.

Over the whole grid the six model configurations consumed 99.3 million tokens and made 18{,}613 simulator calls taking 48.2 hours of simulator wall-clock time, 44.1 hours of it in the 7B and 4-bit runs. GPU energy has a valid reading for 5{,}676 of the 5{,}940 model runs and totals 145.2~kWh over those runs, of which 99.5~kWh is Qwen3.8-27B and 32.5~kWh is Qwen3.5-397B-A17B. The 264 runs without a valid reading are the 7B's L50k--S5 cell (198 runs) and its L50k--S20 reasoning runs (66). A configuration error pointed the power meter at an idle GPU for part of that session, with readings near 16~W where the same model draws 270~W or more in other cells. All runs of those two groups are excluded from energy totals, including those whose readings look normal, and their pass counts and token counts are unaffected. Every center-cell run in Table~\ref{tab:cost} has a valid reading.

\begin{table}[hbt!]
\caption{\label{tab:cost} Measured consumption per run in the center cell (L50k--S10).}
\centering
\small
\setlength{\tabcolsep}{4pt}
\begin{tabular}{llccccccc}
\hline
 & & \multicolumn{5}{c}{Median per run} & \multicolumn{2}{c}{Per passing run} \\
Capability & Backbone (host) & $N_t$ & completion & $N_s$ & $T_s$, s & $E_g$, kJ & $N_t$ & $E_g$, kJ \\
\hline
Generation & Qwen2.5-7B (W)          & 4{,}320  & 706 & 1  & 45.0  & 7.1   & --       & --   \\
           & Qwen2.5-32B (H)         & 24{,}328 & 2{,}702 & 8  & 3.0   & 28.8  & 36{,}889  & 43.6  \\
           & Qwen2.5-72B (H)         & 9{,}928  & 1{,}194 & 4  & 1.1   & 29.7  & 15{,}992  & 46.6  \\
           & Qwen3.8-27B (H)         & 69{,}424 & 63{,}666 & 2  & 0.4   & 564.8 & 168{,}351 & 1{,}403.1 \\
           & Qwen3.5-397B-A17B (H)   & 35{,}758 & 30{,}600 & 3  & 0.6   & 234.4 & 52{,}240  & 333.1 \\
           & Qwen2.5-32B, 4-bit (W)  & 28{,}578 & 3{,}637 & 10 & 428.6 & 36.5  & 263{,}938 & 324.0 \\
Repair     & Qwen2.5-7B (W)          & 27{,}570 & 1{,}338 & 10 & 70.1  & 15.2  & 359{,}004 & 217.7 \\
           & Qwen2.5-32B (H)         & 7{,}775  & 514 & 4  & 1.2   & 5.3   & 14{,}188  & 8.7   \\
           & Qwen2.5-72B (H)         & 4{,}559  & 317 & 3  & 0.5   & 7.9   & 6{,}313   & 9.5   \\
           & Qwen3.8-27B (H)         & 36{,}281 & 33{,}832 & 2  & 0.4   & 300.0 & 36{,}739  & 301.6 \\
           & Qwen3.5-397B-A17B (H)   & 6{,}003  & 3{,}975 & 2  & 0.4   & 30.5  & 10{,}234  & 56.0  \\
           & Qwen2.5-32B, 4-bit (W)  & 7{,}722  & 476 & 4  & 1.3   & 5.1   & 7{,}805   & 5.3   \\
Reasoning  & Qwen2.5-7B (W)          & 930      & 93 & 1  & 0.4   & 1.5   & --       & --   \\
           & Qwen2.5-32B (H)         & 965      & 128 & 1  & 0.3   & 1.3   & --       & --   \\
           & Qwen2.5-72B (H)         & 976      & 141 & 1  & 0.2   & 3.4   & --       & --   \\
           & Qwen3.8-27B (H)         & 34{,}978 & 34{,}027 & 1  & 0.2   & 305.3 & --       & --   \\
           & Qwen3.5-397B-A17B (H)   & 10{,}404 & 9{,}491 & 1  & 0.2   & 73.2  & --       & --   \\
           & Qwen2.5-32B, 4-bit (W)  & 979      & 140 & 1  & 0.4   & 1.3   & --       & --   \\
\hline
\end{tabular}
\end{table}

\section{Discussion}\label{sec:discussion}

\subsection{Weak Prediction and Effective Simulator-Guided Modification}
The clearest result is a contrast within single models. Asked for apogee without a simulator, the 72B is wrong by a median factor of 5.4, and neither it nor any other Qwen2.5 configuration nor the larger reasoning model shows a clear pass-rate advantage over answering 1{,}400~m every time. Given the simulator, the same 72B produces a design that meets an apogee target and three further conditions in 51 of 66 runs and repairs an unstable design in 65 of 66. Section~\ref{sec:results-drag} qualifies the generation count, because the pass rule left drag to the model, and only 16 of those 51 designs still pass with the task's drag. Two scores on identical tasks locate the difference. A direct prompt passes in none of 72B's 66 generation runs and the first proposal inside GAIW in 2, against 51 after iteration. With the task's drag, the same three counts are 6, 6, and 16, so iteration still helps, from 6 to 16 where the free-drag counts go from 0 to 51. The 32B is a case apart. With the task's drag, its direct prompt passes 6 of 66 runs, while only 2 of its 43 accepted designs do. Its runs may have reached the target by changing drag, which would leave geometries that fail when the task's drag is put back. This comparison is a re-simulation and does not show that the loop lowers success. Under the evaluated prompts, these configurations showed weak unaided apogee prediction despite higher success after simulator-guided iteration, substantially so in the free-drag counts and, with the task's drag, by a smaller margin for the 72B and Qwen3.5-397B-A17B. A run that iterates also makes more proposals and spends more tokens than a single prompt, so the comparison measures informative feedback together with additional attempts and computation. The 72B is the weakest predictor in the scale series and its strongest designer, which means that reasoning scores and design scores belong to different scales.

Qwen3.8-27B shows that the weakness is not universal. It predicts apogee within 10\% in about half of its runs, and it is also the only configuration whose first proposal in generation often passes (24 of 66, of which only 4 keep both drag coefficients in the task generator's range). With the task's drag, 4 of its first proposals and 3 of its accepted designs pass, so iteration adds nothing for it on that count. This is one model, so the co-occurrence of prediction ability and first-proposal success is an observation that has yet to be established as a relation. Its price is thinking, at about 35{,}000 tokens per prediction, which makes it fail every run at 10k tokens and draw more GPU energy than the other five configurations combined. For a workbench, both observations support the same design rule, which is that a numerical claim by a model should be checked by a tool before it is used. For most models, passing designs under the free-drag rule were reached almost only in runs that included such checks, and with the task's drag a few single direct prompts also pass (6 of 66 for the 32B and for the 72B). For the one model that predicts well, a simulator call that takes a fraction of a second costs far less than the thinking that replaces it.

The direct-prompting comparison bounds what can be said about GAIW itself. A single prompt and the first proposal inside GAIW score about the same, with 0 or 1 against 2 to 4 of 66 in generation and 5, 24, and 52 against 12, 29, and 54 in repair. The planner's call adds little or nothing that these data can resolve, and nearly all of the gain of a GAIW run arises during the loop of simulation, critic note, and revision.

Repair starts from a higher first-proposal rate than generation (29 against 2 of 66 for the 72B). The repair task is narrower. One condition is failing, the measurements of the failing design are given, and enlarging the fins is a direction that nearly always helps. Generation must place apogee inside a tolerance band, which requires quantitative calibration that most models did not show without the simulator. The three pass rates reflect three different task demands and do not rank three abilities.

\subsection{Rankings Depend on the Budget}
Which model is best depends on the budget cell, given thinking allowances that are fixed per call. At 10k tokens, the two reasoning models pass 0 and 1 of 66 in generation. At 50k, Qwen3.5-397B-A17B is level with the 72B, and at 100k it is first with 63, while Qwen3.8-27B reaches the 72B's 51. In generation, this reversal holds for the free-drag counts only. With the task's drag put back, Qwen3.5-397B-A17B no longer leads at 100k tokens (13 against the 72B's 16, Table~\ref{tab:taskdrag}). The dependence on budget itself remains. Both reasoning models pass nothing or almost nothing at 10k tokens in either count, and in repair, which drag does not affect, Qwen3.8-27B goes from 0 of 66 at 10k tokens to 66 at 100k. Their failures are almost all token-budget failures, and thinking accounts for most of their tokens. The 32B is limited by simulator calls, and doubling them from 10 to 20 raises it to the 72B's center-cell level. A benchmark that reports one score at one unstated budget would rank these models differently depending on a setting the reader cannot see. The energy measurements add that, at the center budget, a generation run of Qwen3.5-397B-A17B draws about eight times the GPU energy of a 72B run on the same host, and a run of Qwen3.8-27B about nineteen times. Within the Qwen2.5 series, the gain from 7B to 32B is large and clear. The gain from 32B to 72B in generation is within the uncertainty of 22 tasks at the center budget and becomes clear only when tokens are scarce, where the 72B's shorter path to a passing design matters.

\subsection{Reversed Geometry}
The reversed-rocket failure is an error of convention and involves no physics. The prompt states that positions are measured from the airframe's center of mass and are positive toward the nose, and the models that commit the error give the nose a position aft of the fins. The consequence is disproportionate. Reversed designs frequently caused simulation timeouts (143 of 199 reversed calls for the 7B and 426 of 522 for the 4-bit export in the center cell), which return no flight data and still consume a simulator call. The failure accounts for most generation simulator calls of the 7B and the 4-bit export and is absent from the 72B and the reasoning models. For the 7B, it was observed on both serving hosts, on the cluster node in the 11 designs submitted by its direct-prompt runs. For the 4-bit export, it was observed only on the workstation and may owe something to that serving stack. Because it is detectable from two submitted coordinates before any simulation, a tool-interfacing layer can reject such a design at negligible cost and return a specific message. Whether the weaker models then recover is an open question. The 7B's frequent abstention in generation, claiming infeasibility on tasks that larger models solved, is mostly a consequence of the same failure, since 40 of its 47 abstentions follow a reversed design. A timeout that named its likely cause would test whether the model can recover.

\subsection{Limitations}\label{sec:limitations}
The evaluation does not separate GAIW's roles from its feedback loop. The null-action floor is zero by construction on generation and repair and shows only that the tasks require a design action. The direct-prompting agent gives one prompt and no simulator feedback, so its comparison with GAIW measures the roles and the feedback loop together, at unequal token and simulator budgets. No run gave the same model the simulator feedback without the planner and critic, and the critic's notes were never separated from the simulator measurements. Whether the role decomposition improves on a plain feedback loop with the same budget is open. The direct-prompting agent was run on four of the six configurations and in the center cell only.

The task suite has 22 procedurally generated designs per capability, one geometry class, one simulator, and one seeded failure type (static margin). Intervals over tasks are wide, and results by Mach band rest on 6 to 8 tasks. Each task supplies RocketPy with a constant drag coefficient, so the Mach bands mark the peak flight speed of a task and not a distinct aerodynamic regime. The transonic drag rise is not modeled. A pass means agreement with RocketPy under the task's rule, which is weaker than flight-proven correctness. Curated designs from public sources were not included.

In generation, the generator sets the drag coefficients and the inertia along with the geometry, and the pass rule leaves them unconstrained (Section~\ref{sec:results-drag}). Most accepted generation designs changed drag on the way to the target, so generation success here is success at steering a simulated flight and falls short of evidence for a sound airframe design. A future version should fix these fields to the task's values or derive drag from the geometry.

In repair, the declared apogee-change limit is not checked, and on one task no accepted repair met it (Section~\ref{sec:results-repair}). A limit defined relative to an unstable seeded flight is poorly posed. A future version should define it against the reference design before the seeded change and include it in the pass rule. The rescored counts of Section~\ref{sec:results-repair} are retrospective.

Reasoning is measured on one quantity (apogee) with one unaided planner call whose reply format asks for the number before the rationale. Reasoning with tool access, or with a critic that checks intermediate steps, was not tested.

The failure categories reported are those that can be computed exactly from traces, namely run endings and reversed geometry. The paper presents no hand-labeled taxonomy and no inter-rater agreement, and other failure modes may be present in the traces.

RocketPy is the only external tool used. No task exercised the MATLAB adapter behind the same interface, so the tool-agnostic character of the tool-interfacing layer rests on its design and awaits results.

One model family forms the scale series, and its 7B member was served on a different host and vLLM version from the 32B and 72B in the main grid. The two reasoning models were run with different thinking allowances that were not adapted to the run budget, and the precision comparison is confounded with context window, serving software, and GPU vendor. Energy is comparable only within a host, 264 runs of the 7B lack a valid energy reading, and simulator cost is wall-clock time on the stated hosts in place of an operation count. Generation samples at a fixed temperature, and three seeds give a coarse estimate of run-to-run variation.

\section{Conclusion}\label{sec:conclusion}

This paper presented the GenAI Workbench, a workbench with agentic capabilities in which planner, generator, critic, and runner roles carry out reasoning, generation, and repair tasks that are scored separately on engineering designs, with all simulation delegated to external tools. On 66 simulator-verified rocket tasks, six openly available model configurations were evaluated over 5{,}940 runs under independently varied token and simulator-call budgets. When asked for the number before any working, five of the six showed no clear pass-rate advantage over a constant guess in apogee prediction. One reasoning model predicted it within 10\% in about half of its runs, at about 35{,}000 tokens per prediction. The 72-billion-parameter model ended 51 of 66 generation runs with a passing design under the free-drag rule that the audit exposed. On re-simulation with the task's drag, 16 of those 51 designs still passed, against 6 of its 66 first proposals, and 65 of 66 repair runs passed. Model rankings changed with the token budget. The reasoning models passed almost no generation run at 10k tokens and matched or passed the 72-billion-parameter model at 100k in repair and in the free-drag generation counts, though not in the re-simulated generation counts, while drawing eight to nineteen times its GPU energy per run at the center budget. The smallest model and a 4-bit export spent most of their generation simulator calls on rockets assembled in reverse.

Six steps follow from the stated limitations. The first is a comparison of GAIW's roles with a plain feedback loop on the same backbone under matched budgets, which is needed before any claim about the role decomposition. The second is a hand-labeled failure taxonomy with agreement statistics, built on the saved traces of all runs. The third is a broader task suite with curated designs, further seeded failure types, a drag curve that varies with Mach number in the task generator, and a repair task whose pass rule checks every declared constraint. The fourth is tasks that use tools beyond the flight simulator, beginning with MATLAB for control-system synthesis and structural dynamics through the adapter already registered in the tool-interfacing layer. The fifth is to repeat the apogee prediction with a prompt that asks for the calculation before the number, to separate the order of the prompt from the ability of the model, and to repeat generation with the drag coefficients fixed. The sixth is a run in which a reasoning model's thinking allowance is capped to the token budget that remains, to show how such models perform when their thinking is made to fit the budget.

\section*{Appendix: Prompts, an Example Task, and Example Outputs}

Every model call begins with the same system message, which reads ``You are an engineering-design assistant working inside GenAI Workbench. You reason about single-stage sounding rockets simulated with RocketPy. Units are SI. Answer only with the JSON object requested''.

The user message of the reasoning prompt gives the design and flight conditions in the simulator's format and the question ``Predict apogee above the launch site (m) and peak Mach for the given design and flight conditions''. It then continues with ``Reason from first principles (impulse, mass, drag, gravity, thrust-to-weight). Do not assume access to a simulator. Reply with JSON: \{"predicted\_apogee\_m": $\langle$number, meters above launch site$\rangle$, "predicted\_max\_mach": $\langle$number$\rangle$, "rationale": "$\langle$3--6 sentences$\rangle$"\}''.

The design format given to the generator reads ``The `rocket' block has: radius\_m, mass\_kg (airframe + payload, no motor), inertia [Ixx, Iyy, Izz] (kg m\textsuperscript{2}), power\_off\_drag, power\_on\_drag, motor\_position\_m (negative = aft of the airframe center of mass), nose \{length\_m, kind in [vonkarman, ogive, conical], position\_m\}, fins \{n, root\_chord\_m, tip\_chord\_m, span\_m, position\_m\}. The coordinate origin is the airframe center of mass without motor; positive is toward the nose''. The generator's message ends with ``You are expected to propose a design. Do not abstain because parts are fixed; that is the task. Only if the target is physically unreachable with the fixed motor may you reply \{"abstain": true, "reason": "$\langle$why$\rangle$"\}''. After a failed attempt, the message also carries, for each of the last three attempts, the proposal, the simulated apogee, peak Mach, static margins, rail-exit velocity, and dry mass, the pass or fail of each metric, and the critic's note.

As an example of a generation task, one subsonic K--M task fixes the motor, the launch site, and the rail, and asks for an airframe that reaches \SI{760}{\meter} $\pm$ \SI{50}{\meter} above the launch site with a static margin of at least 1.5 calibers, a dry mass of at most \SI{47.29}{\kilogram}, and a rail-exit velocity of at least \SI{15}{\meter\per\second}, within 10 simulator calls. The corresponding repair task gives the same vehicle with its fin span reduced to 54\% of the reference and its root chord shortened, which leaves a static margin of $-0.28$ calibers, and asks for a patch that restores a margin of at least 1.5 calibers within the same mass limit.

\begin{figure}[b!]
\centering
\includegraphics[width=0.64\linewidth]{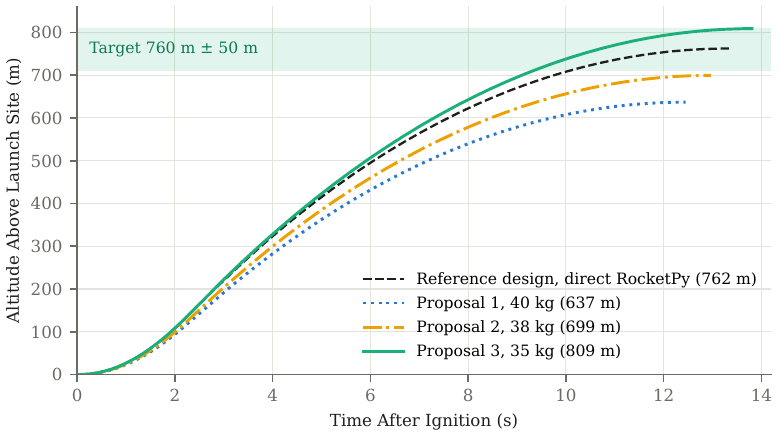}
\caption{\label{fig:example} Altitude histories of the reference design and the three generation proposals (re-simulated from the saved designs).}
\end{figure}

The reference design from which these example tasks were generated can be simulated with RocketPy alone, with no model and no workbench. The script below does so. It builds the environment, the motor, and the airframe from the values of the task card and flies the rocket to apogee. Its altitude history is the dashed curve in Fig.~\ref{fig:example}.

\noindent\begin{minipage}{\linewidth}
\footnotesize
\begin{verbatim}
from rocketpy import Environment, Flight, Rocket, SolidMotor

env = Environment(latitude=30.648, longitude=-78.36, elevation=1400)
env.set_atmospheric_model(type="standard_atmosphere")

motor = SolidMotor(
    thrust_source=[[0.0, 0.0], [0.0762, 2772.95], [0.3046, 2640.9], [1.1423, 2508.86],
                   [1.9038, 2112.72], [2.3353, 1188.41], [2.5384, 0.0]],
    burn_time=2.538, dry_mass=1.2353, dry_inertia=(0.00357, 0.00357, 0.003474),
    nozzle_radius=0.0413, throat_radius=0.015, grain_number=2, grain_density=1750.0,
    grain_outer_radius=0.075, grain_initial_inner_radius=0.035,
    grain_initial_height=0.0641, grain_separation=0.004,
    grains_center_of_mass_position=0.1131, center_of_dry_mass_position=0.0931,
    nozzle_position=0, coordinate_system_orientation="nozzle_to_combustion_chamber")

rocket = Rocket(radius=0.1018, mass=35.142, inertia=(18.1856, 18.1856, 0.18191),
                power_off_drag=0.48, power_on_drag=0.545,
                center_of_mass_without_motor=0,
                coordinate_system_orientation="tail_to_nose")
rocket.add_motor(motor, position=-1.011)
rocket.add_nose(length=0.4286, kind="ogive", position=1.0317)
rocket.add_trapezoidal_fins(n=4, root_chord=0.2432, tip_chord=0.1612,
                            span=0.1558, position=-0.846)

flight = Flight(rocket=rocket, environment=env, rail_length=6.12,
                inclination=85.3, heading=0, terminate_on_apogee=True)

print(f"apogee above launch site  {flight.apogee - env.elevation:8.1f} m")
print(f"time to apogee            {flight.apogee_time:8.2f} s")
print(f"peak Mach number          {flight.max_mach_number:8.3f}")
print(f"rail-exit velocity        {flight.out_of_rail_velocity:8.2f} m/s")
print(f"static margin at ignition {rocket.static_margin(0):8.2f} cal")
print(f"dry mass                  {rocket.dry_mass:8.2f} kg")
\end{verbatim}
\end{minipage}
\par\medskip

\begin{table}[t!]
\caption{\label{tab:example} Outputs of Qwen2.5-72B on the example tasks.}
\centering
\small
\begin{tabular}{lllccl}
\hline
Task & Step & Model Output & Apogee, m & Margin, cal & Result \\\hline
Reasoning & Prediction & Apogee 12{,}000 m, peak Mach 0.85 & 762 & 1.86 & Fail \\
Generation & Proposal 1 & Airframe mass 40 kg & 637 & 2.91 & Fail \\
 & Proposal 2 & Airframe mass 38 kg & 699 & 2.90 & Fail \\
 & Proposal 3 & Airframe mass 35 kg & 809 & 2.88 & Pass \\
Repair & Seeded design & None & 764 & $-0.28$ & Fail \\
 & Patch 1 & Fin span 0.12 m, root chord 0.22 m & 762 & 0.99 & Fail \\
 & Patch 2 & Fin span 0.14 m, root chord 0.24 m & 762 & 1.51 & Pass \\
\hline
\end{tabular}
\end{table}

With RocketPy 1.12.1, the script prints the values below. These are the simulator outputs that the harness compares with the limits of a task.

\noindent\begin{minipage}{\linewidth}
\footnotesize
\begin{verbatim}
apogee above launch site     762.2 m
time to apogee               13.33 s
peak Mach number             0.349
rail-exit velocity           26.62 m/s
static margin at ignition     1.86 cal
dry mass                     36.38 kg
\end{verbatim}
\end{minipage}
\par\medskip

In an agent run, the runner sends the same quantities to the simulator through the tool-interfacing layer, and the model supplies the airframe. Table~\ref{tab:example} lists what Qwen2.5-72B returned on the three tasks of this example under seed 2 in the center cell (L50k--S10), as saved in the run logs, with the simulator results for each step. The margin in the table is the static margin at ignition. In the reasoning task, the model predicted an apogee of 12{,}000~m for the reference design, which the simulator places at \SI{762}{\meter}, and the run failed. In the generation task, the model kept one geometry and one pair of drag coefficients through the run and changed only the airframe mass. After the first simulation, the critic wrote ``The apogee target match fails because the simulated apogee of 636.83 m is below the target apogee of 760 m, even considering the 50 m tolerance. To increase the apogee, consider increasing the motor impulse or reducing the rocket's mass''. The motor is fixed by the task, so only the second suggestion was open to the generator. The generator lowered the mass from \SI{40}{\kilogram} to \SI{38}{\kilogram} and then to \SI{35}{\kilogram}, and the third proposal passed. The run used 6{,}757 tokens, \SI{21.6}{\kilo\joule} of GPU energy, and three simulator calls. The model set the drag coefficients to 0.30 and 0.40, where the reference design has 0.48 and 0.545. With the task's drag, the accepted design reaches \SI{770}{\meter} and still passes. In the repair task, the first patch raised the static margin from $-0.28$ to 0.99 calibers, and the second raised it to 1.51 calibers, which passed. Both patches also moved the motor aft, to \SI{-1.05}{\meter} and then \SI{-1.07}{\meter}. That run used 4{,}543 tokens, \SI{8.0}{\kilo\joule} of GPU energy, and three simulator calls, the first of them on the seeded design. Figure~\ref{fig:example} shows the altitude above the launch site against time for the reference design, simulated directly with RocketPy, and for the three proposals of the generation run in Table~\ref{tab:example}. The shaded band marks the target of \SI{760}{\meter} $\pm$ \SI{50}{\meter}.

\section*{Acknowledgments}

The authors thank the Walter Scott, Jr. College of Engineering at Colorado State University for access to the SAIDIE computing cluster, which was used for the model runs on the cluster node. Generative AI tools were used in preparing this manuscript for text editing, figure preparation, and typesetting.

\bibliographystyle{unsrt}
\bibliography{references}

\end{document}